\documentclass[a4paper,fleqn,numbers]{cas-sc}

\usepackage[numbers,sort&compress]{natbib}
\setcitestyle{square,comma}

\usepackage{caption}
\usepackage{subcaption}
\usepackage{listings}
\usepackage{xcolor}

\definecolor{codegreen}{rgb}{0,0.6,0}
\definecolor{codegray}{rgb}{0.5,0.5,0.5}
\definecolor{codepurple}{rgb}{0.58,0,0.82}
\definecolor{backcolour}{rgb}{0.95,0.95,0.92}
\def\tsc#1{\csdef{#1}{\textsc{\lowercase{#1}}\xspace}}
\tsc{WGM}
\tsc{QE}
\newcommand{\subsubsubsection}[1]{\paragraph{#1}\mbox{}\\}
\usepackage{fancyhdr} 
\newcommand{\preprintfooter}{%
  \fancyhf{}%
  \renewcommand{\headrulewidth}{0pt}%
  \renewcommand{\footrulewidth}{0.4pt}%
  \fancyfoot[L]{\parbox[t]{0.9\textwidth}{\scriptsize
    \textbf{Preprint --- not peer reviewed.} This version predates peer review
    and differs from the published article. Please cite the published version:
    A.~Rai, \emph{Neurocomputing} 714 (2027) 135795,
    \href{https://doi.org/10.1016/j.neucom.2026.135795}{doi:10.1016/j.neucom.2026.135795}.
    Licensed under
    \href{https://creativecommons.org/licenses/by-nc-nd/4.0/}{CC BY-NC-ND 4.0}.}}%
  \fancyfoot[R]{\scriptsize\thepage}%
}
\fancypagestyle{first}{\preprintfooter}
\fancypagestyle{pprintTitle}{\preprintfooter}
\AtBeginDocument{\pagestyle{fancy}\preprintfooter}
\begin{document}
\let\WriteBookmarks\relax
\def\floatpagepagefraction{1}
\def\textpagefraction{.001}

\shorttitle{}    

\shortauthors{Arpit Rai}  

\title [mode = title]{Local Block Instance Normalization}  


\tnotetext[1]{Code available at: https://github.com/arpit196/local-block-instance-normalization} 

%

\author[1]{Arpit Rai}[orcid=0000-0002-2884-1122]

\cormark[1]

\fnmark[1]

\ead{arpit.manu6@gmail.com}


\credit{Conceptualization, Investigation, Formal Analysis, Methodology, Data Curation, Experimentation, Validation, Visualization, Resources, Writing-original draft, Writing-review \& editing}

\affiliation[1]{organization={DPDGroup UK},
            addressline={Broadwell Road}, 
            city={Oldbury},
            postcode={B680JH}, 
            state={West Midlands},
            country={United Kingdom}}

\cortext[1]{Corresponding author}



\begin{abstract}
Deep Convolutional Neural Networks (CNNs) often rely on non-robust style features, such as texture and contrast, which limit their generalization under non-uniform perturbations and distribution shifts. While Batch Normalization (BN) and Instance Normalization (IN) address covariate shifts, they suffer from statistical globality: while BN computes statistics across the entire batch, IN computes it across the whole image, coupling the normalization between images or image regions. Thus, they fail to account for spatially varying corruptions (e.g., localized shadows or blurs) or distribution shifts from style variations, while remaining highly sensitive to outliers. In this paper, we propose Local Block Instance Normalization (LBIN), a novel normalization scheme that computes statistics within localized sliding windows. This approach decouples normalization across regions, allowing CNNs to achieve invariance to non-uniform style variations. To further enhance robustness against noise and adversarial perturbations, we replace the outlier-sensitive standard deviation with Mean Absolute Deviation (MAD). Recognizing that some style features are task-relevant, we implement a learnable weighted combination of LBIN and BN. Our experiments on CIFAR-10/100, ImageNet, and Pascal VOC 2007 demonstrate superior robustness to diverse image corruptions and adversarial attacks; notably, LBIN achieves a 51.1\% reduction in mean corruption error (mCE) compared to Batch Normalization, outperforms Group Normalization and Instance Normalization, and achieves a 0.73 improvement in mCE over Batch Instance Normalization on the CIFAR-10 dataset. LBIN also exhibits significant adversarial resilience, yielding a $29.45\%$ lower error rate than BN under PGD attacks ($\epsilon = 0.03$)
\end{abstract}


\begin{highlights}
\item Proposed Local Block Instance Normalization (LBIN), a novel normalization method for training deep neural networks, which computes normalization statistics within localized windows to decouple normalization across regions, leading to improved robustness on a diverse set of corruptions.
\item Introduces the use of mean absolute deviation (MAD) instead of the standard deviation to improve robustness against outliers and image perturbations.
\item Our method implements a weighted combination of local instance normalization, which provides robustness to non-uniform style variations, and global batch normalization, which retains useful structural and style features.
\item A \textbf{51.1\%} reduction in mean Corruption Error (mCE) compared to Batch Normalization on the CIFAR-10-C dataset demonstrated that our method possesses superior robustness against diverse image corruptions.
\item Demonstrated significantly superior robustness of our method against diverse and complex adversarial attacks compared to that of Batch Normalization.
\end{highlights}


\maketitle

\section{Introduction}\label{sec1}
Visual images contain a plethora of features that can be useful for classification tasks. Deep Convolutional Neural Networks (CNNs) have achieved state-of-the-art performance across various computer vision tasks. However, their success hinges on \emph{non-robust} style features, such as texture and image contrast, that are superfluous and introduce extra variability that can negatively impact the generalization performance of an image classifier. While humans are inherently invariant to changes in illumination, contrast, or localized noise, CNNs remain highly vulnerable to these variations. This lack of robustness is particularly evident under non-uniform perturbations, such as spatially varying shadows, localized blurs, and adversarial noise \citep{szegedy2014intriguingpropertiesneuralnetworks}, which can significantly degrade classification performance by introducing distribution drift.

The core challenge to achieve invariance lies in how feature maps are normalized. Ideally, a normalization scheme should strip away irrelevant style and lighting variations while preserving semantic structures. However, existing methods suffer from a fundamental limitation: statistical globality.

Batch Normalization \citep{pmlr-v37-ioffe15} was introduced to address the issue of \emph{covariate shift} by normalizing each feature using batch-wise mean and variance. However, the dependence of these statistics on the whole batch introduces two primary limitations: 

\textbf{Domain sensitivity}: Batch normalization assumes that the test-time distribution matches the training distribution. When the model encounters image corruptions that introduce large deviations in the feature distributions (e.g., weather effects and sensor noise), these learned statistics become inaccurate, leading to catastrophic performance drops.  

\textbf{Adversarial vulnerability}: The dependence on global batch statistics makes the models susceptible to adversarial perturbations \citep{szegedy2014intriguingpropertiesneuralnetworks} that exploit the model's susceptibility to high-frequency global shifts.

Instance normalization (IN) \citep{ulyanov2017instancenormalizationmissingingredient} is a specific normalization approach that addresses these issues by eliminating the style and contrast variations per image by using the per-image mean and variance statistics. These qualities made Instance Normalization an excellent choice for style-transfer tasks. Due to its ability to normalize style variations and alleviate the impact of viewpoint and illumination variations, IN can be a useful tool to train deep CNNs that generalize well to style variations. However, IN suffered from the following problems:

\textbf{Non-uniform perturbations:} Instance Normalization computes a single mean and variance statistic computed over the full image per feature, leaving them susceptible to non-uniform style and lighting variations, which are common in the real world. For example, the effects of illumination or contrast changes can differ in shadowed regions from a regularly lit region, which requires different normalization parameters. Similarly, non-uniform illumination changes can create localized style variations that cannot be addressed by instance normalization due to its reliance on global image statistics. 

\textbf{Outlier sensitivity:} Standard deviation $\sigma$ is a statistic that is highly influenced by outliers, and its use in normalization leaves both batch normalization and instance normalization highly susceptible to outliers. A small cluster of noisy pixels or an adversarial patch can skew the global $\sigma$, distorting the normalized features of the entire image map.

To overcome the above challenges and improve the generalization of the deep CNNs to different style variations, we propose local block instance normalization (LBIN), a novel method that computes the normalization statistics within localized sliding windows around each pixel. This decouples the normalization of different regions and images, allowing the model to adapt to non-uniform style variations. Furthermore, to enhance robustness and mitigate the impact of outliers and noise, we replace standard deviations with Mean Absolute Deviation (MADs) for feature normalization due to its lower susceptibility to outliers.  

Furthermore, since IN aggressively removes even those style variations which can be useful for classification, for instance, the detection of fur texture which can be useful for recognizing the images of certain animals, we merge the strengths of our LBIN and batch-normalization by learning a weighted combination of both the normalization schemes per feature. Surprisingly, we also observed that models trained under our LBIN method were significantly more robust against different \emph{adversarial attacks} than those trained with regular batch normalization.

Overall, our work makes the following contributions:
\begin{itemize}
    \item \textbf{Non-uniform style invariant normalization}: We introduce a novel normalization technique specifically designed for deep CNNs that allows the network to learn representations that are invariant to both uniform and, critically, non-uniform style and contrast variations. Through rigorous experiments, we demonstrate the superior robustness of our method to diverse and strong image corruptions.
    \item \textbf{Enhanced robustness to adversarial attacks}: Through extensive experiments, we demonstrate that models trained through our LBIN scheme exhibit significantly greater robustness to strong adversarial attacks compared to models utilizing Batch Normalization. This underscores the effectiveness of our scheme in training robust and reliable models that are important in security critical applications.

Extensive experiments on different image classification benchmarks, including the CIFAR, ImageNet, and Pascal VOC 2007 datasets, demonstrated enhanced performance and robustness of models trained with our LBIN scheme to common image corruptions, compared to other standard baselines such as Batch, Instance, and Group Normalization \citep{wugroup}.

To explain the different components of our model and to demonstrate its greater robustness to different image corruptions, we have organized the paper as follows. In Section 2, we review related works on normalization schemes and model robustness. Section 3 provides a detailed implementation and mathematical framework for our LBIN scheme and MAD-based statistics. Section 4 details the model architecture and experimental configurations, as well as the procedures for applying different corruptions and adversarial attacks to images. Section 5 provides the results of our models on the different datasets and a comparative analysis of the robustness of our method compared to competitive normalization schemes. Section 6 discusses the results and provides a supporting theoretical exposition of LBIN's superior robustness. Section 7 concludes with potential future directions.
    
\end{itemize}

\section{Related Works}
\subsection{Normalization techniques in deep learning}
Normalization methods, such as the Batch Normalization (BN) \citep{pmlr-v37-ioffe15}, have become widely used methods in the training of deep neural networks. Batch normalization effectively mitigates \emph{covariate shift} and improves network generalization by normalizing the activations of hidden units using the mean and variance statistics computed over a mini-batch. 

However, BN's performance may degrade with smaller batches due to unreliable batch statistics. Moreover, BN assumes that the feature distribution of the training-set statistics will exactly match that of the test set. To address the batch dependence of BN, several alternative normalization techniques were developed. These include \emph{Layer Normalization} (LN) \citep{ba2016layer}, which normalizes features across channels within a single sample, making it independent of batch size and particularly suitable for recurrent neural networks. Group normalization \citep{wugroup} partitions the input channels into groups and utilizes the group-wise statistics to reduce its reliance on batch statistics. Furthermore, dividing the channels into groups reduces the statistical dependence between channels, making the method more \emph{local} and thus, robust. Similarly, weight normalization (WN) \citep{NIPS2016_ed265bc9} and batch renormalization \citep{ioffe2017batchrenormalizationreducingminibatch} each address specific concerns of batch-normalization. Despite their improvements, these works focus on stabilizing the training process and improving the generalization of the network, without explicitly addressing the impact of style variations on the CNN classifier's performance. 

Instance Normalization (IN), a method developed to improve the network performance on style transfer tasks, has demonstrated the ability to learn style-invariant representations for image classification. \citep{nam2019batchinstancenormalizationadaptivelystyleinvariant} combined the strengths of batch and instance normalization to propose batch-instance normalization (BIN) \citep{nam2019batchinstancenormalizationadaptivelystyleinvariant}. BIN can adaptively balance the influence of batch and instance normalization by selectively suppressing or enhancing the style information for each feature based on the relevance of the corresponding information to the classification task. Their proposed method allowed the network to automatically select the correct normalization scheme for each features. While BIN presents a significant stride towards adaptive style invariant models, current methods have failed to address the impact of non-uniform style variations on the generalization of the network. Our present work focuses on addressing this challenge, proposing methods to learn features that are robust to both uniform and non-uniform style variations.

\section{Architecture}
In this section, we describe the proposed normalization framework in greater detail. We first introduce the mathematical formulation of Local Block Instance Normalization (LBIN), followed by the gating mechanism used to synergistically integrate LBIN with Batch Normalization (BN). 

\subsection{Local Block Instance Normalization}
To overcome the problems faced by the Instance Normalization scheme and decouple the normalization statistics from global image variations, we propose Local Block Instance Normalization (LBIN), where we compute the mean and variance at each pixel locally within a sliding window of size $M\times N$. 

More specifically, given an input feature map $V\in\mathbb{R}^{H\times W \times C}$, let $v_{i,j}$ denote the activation at location $(i,j)$. We first computed the local mean statistics at each pixel using
\begin{equation}
    \mu_{i,j} = \frac{1}{M \cdot N}\sum_{x=i-\lfloor M/2\rfloor}^{i+\lfloor M/2 \rfloor}\sum_{y=j-\lfloor N/2 \rfloor}^{j+\lfloor N/2\rfloor} v_{x,y} 
\end{equation}
where $M$, $N$ are the width and height of the local window around the pixel.

Standard normalization techniques use the $L_2$ norm or variance in the denominator, which makes them more susceptible to outliers such as shot noise or image corruptions. To enhance robustness against outliers, we utilize the mean absolute deviation (MAD), derived from the $L_1$ norm. The normalized activations are now defined as follows.

\begin{equation}
    v_{i,j} = \frac{v_{i,j} - \mu_{i,j}}{\frac{1}{MN}\sum_{x=i-\lfloor M/2\rfloor}^{i+\lfloor M/2 \rfloor}\sum_{y=j-\lfloor N/2 \rfloor}^{j+\lfloor N/2\rfloor}|v_{x,y}-\mu_{i,j}|+\epsilon}
\end{equation}

By opting for the $L_{1}$ based mean absolute deviations (MAD) instead of the variance, the denominator becomes less sensitive to variations in pixel intensities, making the learned representation more robust to high-frequency noise and outliers induced by style and domain variations.

\subsection{Integrating LBIN and BN via learnable gates}
Although our local instance normalization can effectively mitigate the impact of style variations on features, it may also remove certain style features that contain discriminatory information that might be essential for classification. For example, the distinctive fur texture of animals such as cats can serve as a valuable cue for classification. Since batch normalization applies normalization at the batch level, it preserves such style information, whereas instance normalization aggressively removes it. 

Thus, to harness the complementary strengths of both local and global normalization, we implement a gated fusion mechanism. This lets the network dynamically calibrate the influence of each normalization scheme per feature. This can be done by learning a gate parameter $g$ for each feature per layer, which decides the weightage to put on each normalization scheme for different features.

Let $\mathbf{x_{LBIN}}$ and $\mathbf{x_{BN}}$ denote the outputs of our local block instance normalization and batch normalization for a network layer, respectively. We define the fused output as a channel-wise convex combination:
\begin{equation*}
    \mathbf{o} = (\mathbf{g}\odot\mathbf{x_{LBIN}} + (1-\mathbf{g})\odot\mathbf{x_{BN}})\odot\gamma + \beta
\end{equation*}

where $\mathbf{x_{LBIN}}$ is the output of local block instance normalization, $\mathbf{x_{BN}}$ is the output of batch normalization, $\gamma$, $\beta \in \mathbb{R}^C$ are the scale and shift parameters used in batch normalization, and $\mathbf{g} \in \mathbb{R}^C$ is the gating vector whose $i_{th}$ element modulates the contribution of $LBIN$ for the $i_{th}$ channel. Each element of the vector $g_i$ is constrained to be between 0 and 1. This constraint can be applied by clipping the $g$ parameters between [0,1] after each gradient update. Mathematically, the update operations for the gating parameters can be written as
\begin{equation}
    \mathbf{g} \leftarrow clip_{(0,1)}(\mathbf{g}-\eta\Delta \mathbf{g})
\end{equation}

As training progresses, the evolution of $\mathbf{g}$ reveals the normalization preference for each layer. Higher importance is given to local block instance normalization for irrelevant style features, where $g$ gets closer to 1, whereas batch-normalization gets higher weightage for features with $g\approx0$. This adaptive weighting stabilizes the gradient flow and yields models with significantly higher empirical robustness compared to fixed normalization schemes such as batch norm. 

Figure 4 depicts the distribution of the learnable gating parameters ($\textbf{g}$) values between different layers of a VGG-16 network. The visualization reveals a clear trend: earlier layers have higher $g$ values, indicating a heavy reliance on local instance normalization to aggressively filter out irrelevant style variations from the images. As the network depth increases, there is a shift towards Batch Normalization, suggesting that once the local style based perturbations have been filtered out, the model prioritizes the global normalization statistics provided by the BN, to refine high level feature statistics for classification.

\begin{figure}
    \centering
    \includegraphics[width= 9cm,height=4.5cm]{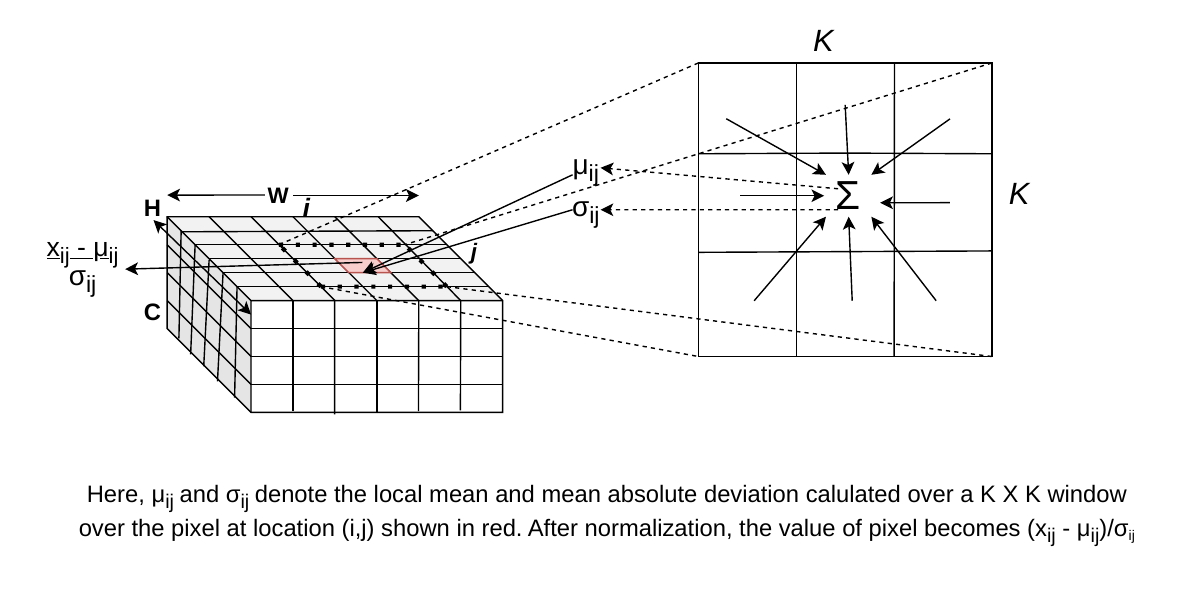}
    \caption{Figure illustrating our LBIN method. For the pixel at $i$,$j$ (shown in red), the mean $\mu_{ij}$ and the standard deviation $\sigma_{ij}$ are first computed by summing up the corresponding values and their difference from the mean from the surrounding pixels in a $K\times K$ square (calculations shown by the summation symbol $(\Sigma)$ in the expanded view). The value of the pixel at $i,j$ is then standardized by subtracting this local mean ($\mu_{ij}$) and dividing by the local standard deviation ($\sigma_{ij}$). Here, H, W, and C denote the height, width, and number of channels in the feature map, respectively.}
\end{figure}

\begin{figure*}
    \centering
    \includegraphics[width= 10cm,height=8cm]{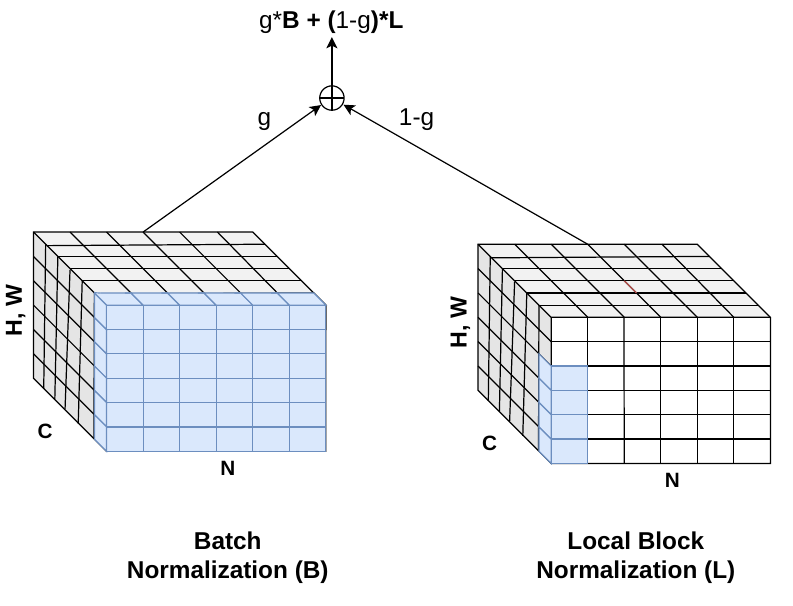}
    \caption{This figure demonstrates our Local Block Instance normalization (LBIN) as a synthesis of Local Block Normalization $(L)$ and Batch Normalization $(B)$. Since the Local Block Instance Normalization is computed from only a few neighboring pixels, it is invariant to style shifts and is independent of the other images in the batch. While the local component ($L$) maintains invariance to style shifts, it lacks the broader stylistic information captured by Batch Normalization ($B$), which can be beneficial for generalization. By employing a learned convex combination via the gate parameter $\alpha$, LBIN adaptively balances these two schemes to achieve superior normalization performance.}
\end{figure*}

\begin{figure*}
    \centering
    \includegraphics[width= 15cm,height=12.5cm]{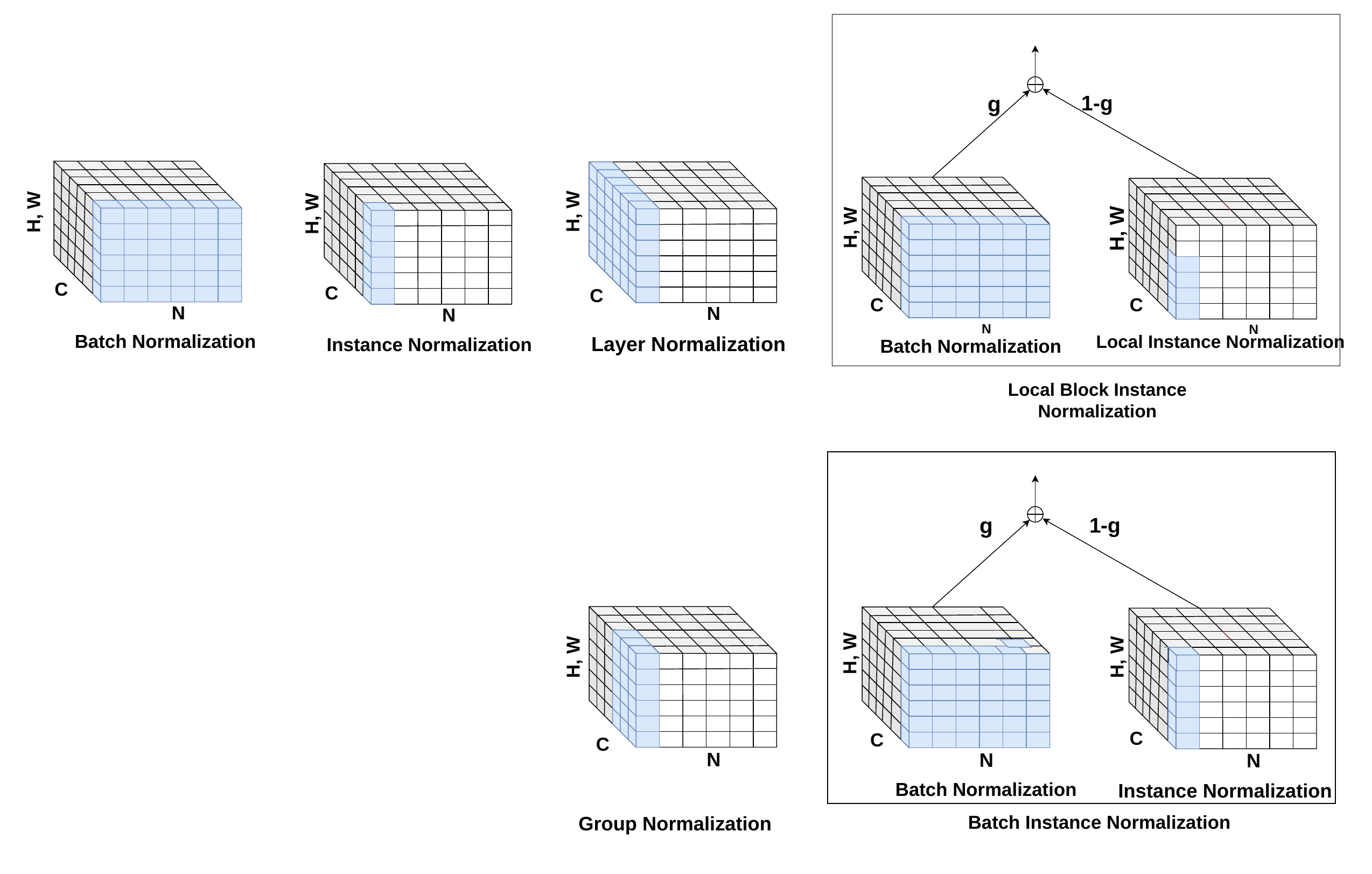}
    \caption{Visual comparison of different normalization methods. The different subfigures show different normalization schemes on a feature map, with $N$ as the batch axis, $C$ as the channel axis, and H,W as the spatial dimensions. The pixels in blue are the ones grouped and normalized by the same mean and variance, computed by aggregating their values.}
\end{figure*}

\begin{figure*}
    \centering
    \includegraphics[width= 12cm,height=6cm]{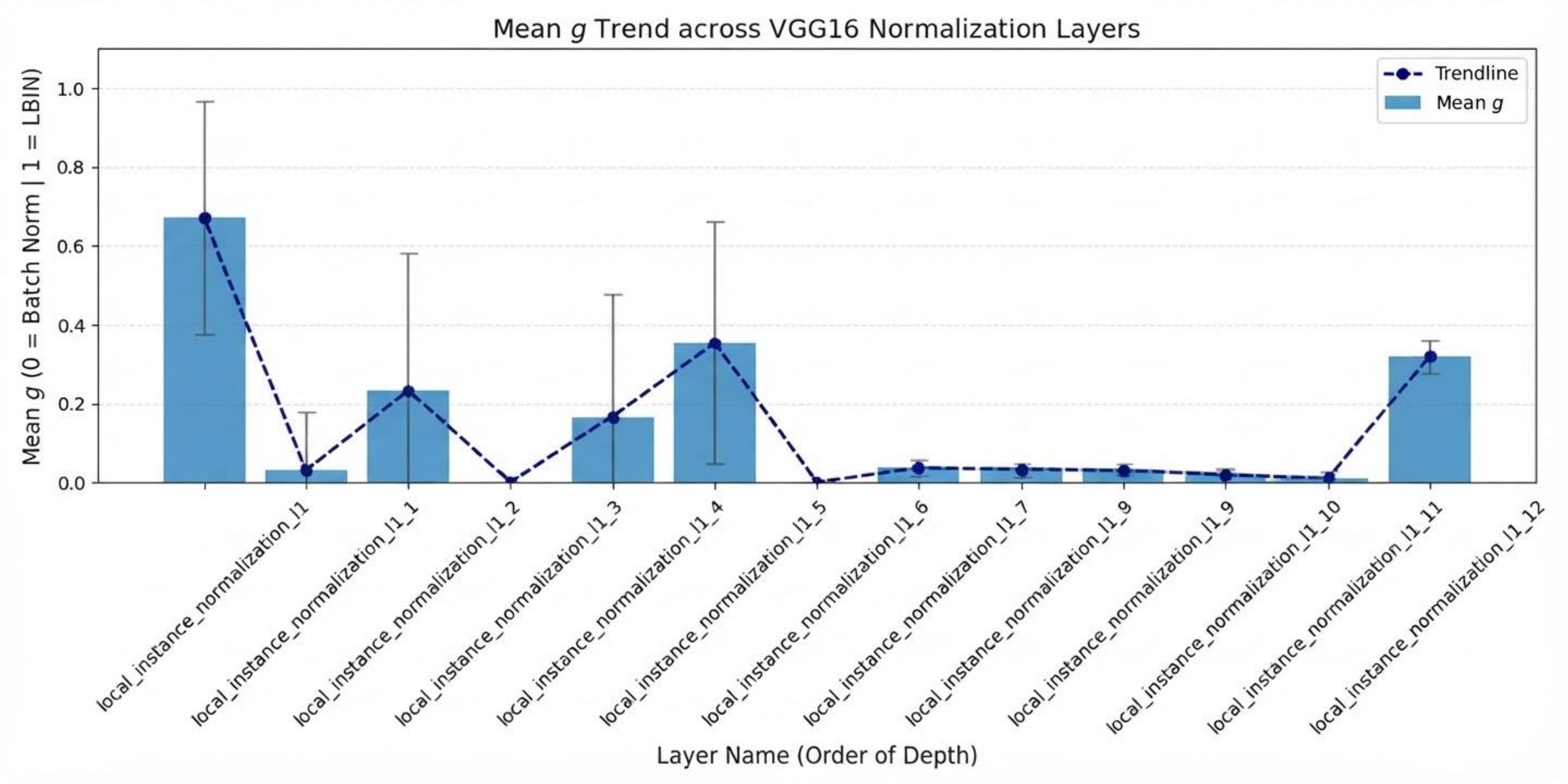}
    \caption{Figure illustrating the distribution of the gate parameters $\mathbf{g}$ across different LBIN layers of a VGG-16 model trained on CIFAR-10. The top of the blue bars connected by dots corresponds to the mean value of the gate parameter for that layer. The black bars show the spread of the gate values and correspond to their standard deviation. The dark blue line connecting these dots show the trend across the layers. From this trend, we can see that the early layers favor instance-normalization to learn more style invariant features while the later layers favor Batch Normalization.}
\end{figure*}

\section{Experiments}
\subsection{Datasets}
We evaluated the performance of the proposed normalization method across three standard computer vision benchmarks of varying complexity:

\textbf{CIFAR-10 and 100 datasets.} \citep{krizhevsky2009learning} The CIFAR-10 dataset is part of the 80 million tiny-image dataset and consists of 60000 $32 \times 32$ color images divided into 10 categories, with 6000 images per category. It is organized into 50000 training images and 10000 test images \citep{krizhevsky2009learning}. The CIFAR-100 dataset is similar to the CIFAR-10 dataset with the same number of train and test images of size $32 \times 32$, but contains images from 100 categories. Thus, there are a tiny number of images (500) belonging to each category in the training set. 
\newline \textbf{ImageNet-1K (ILSVRC 2012).} To assess the scalability of our method to larger datasets, we utilize the ImageNet dataset \citep{5206848}, which contains approximately 1.28 million training images and 50,000 validation images across 1,000 object categories. This dataset serves as the primary benchmark for large-scale visual recognition.
\newline \textbf{PASCAL VOC 2007} \citep{everingham2010pascal}. The VOC 2007 dataset is an object detection dataset that contains 9963 images across 20 different commonly occurring categories, such as person, cat, etc., with 2510 images in the training set, 2501 images in the validation set, and 4952 images in the test set. Each image contains one or more objects and a rectangular bounding box around them that indicates their location. The detector's task is to detect all of them and draw a rectangular bounding box over each one that overlaps as much as possible with the ground-truth bounding box. We trained our models on a combination of training and validation sets and tested their robustness on the test set of this dataset. To ensure that our robustness evaluations were not skewed by long-tailed classes, we curated and tested our model on a balanced test subset. This subset consists of 1000 images, with 50 images per class, to ensure an equal distribution across classes. This provides an unbiased baseline for comparing how different normalization methods, including our LBIN, perform under different image perturbations.

\subsection{Data Preprocessing}

For the \textbf{CIFAR datasets}, we normalized each image in the dataset by subtracting the channel-wise mean and dividing by the channel-wise standard deviation for each pixel. The statistics of each of the three image channels (R,G, and B) were computed independently across the training set. 
\newline For \textbf{ImageNet}, we implement a robust stochastic augmentation pipeline to improve generalization. The images are first rescaled using bilinear interpolation such that each side is 256 pixels. During training, we applied a random $224 \times 224$ crop. Further stochastic transformations included horizontal flipping (with probability $p=0.5$), brightness adjustment ($\Delta_{max}=0.2$), and contrast perturbation (in the range $[0.8, 1.2]$). Finally, the values were clipped to the $[0, 255]$ range before performing channel-wise standardization.
\newline For the \textbf{Pascal VOC 2007} dataset, each image was resized so that the shorter side is 600 pixel long, whereas the longer side was capped at 1000 pixels. The bounding boxes were also resized accordingly. Horizontal flipping was applied to both the images and the bounding boxes with a probability of 0.5 during training only. Furthermore, centering is applied by subtracting the \emph{mean pixel} from every pixel. 
\subsection{Network and experimental configurations}

\subsubsection{Architectures and Normalization methods}

\textbf{CIFAR datasets:} Our model is a variant of the VGG-16 \citep{simonyan2015deep} deep convolutional network with some differences. Specifically, we introduced a skip connection by concatenating the global average-pooled output of the final layer of the third block with the input of the final fully connected layer preceding the softmax layer. Additionally, instead of ReLU, we used Leaky-ReLU with a negative slope of 0.1 as an activation function in all layers. We used a weight decay of 0.0005 in all the layers. In addition, a dropout of 0.4 was applied to the output of all convolutional layers, except those that were at the end of the blocks, and a dropout of 0.5 was applied to the last fully connected layer before the softmax layer. 

Different normalization methods, including BN, IN, GN, BIN, and our local block instance normalization (LBIN), were applied to this model to assess and compare their robustness and impact on the model's performance. In our LBIN, we used local patches of size $6\times 6$ to compute the normalization statistics at each pixel.

\textbf{PASCAL VOC:}, we employed the Faster-RCNN object detector model \citep{ren2015faster} with a VGG-16 backbone (pretrained on the ImageNet data set) and applied the normalization method only to the first two blocks (the first 4 layers with 64 and 128 hidden units, respectively) due to memory constraints. We used windows of size $6\times 6$ for the normalization, and unlike the CIFAR variant, this model retained standard ReLU activations. A weight decay of 0.0005 was used in each layer, while no dropout was used. 

\textbf{Imagenet:} We used pre-trained Resnet-18 model on this dataset. To evaluate LBIN and Batch Instance Normalization (BIN), we initialized their statistics using the pre-trained BN values before fine-tuning the models for several epochs. For this dataset, we used windows of sizes of 9,4, and 3 in the local component of our normalization scheme for layers with 64, 256, and 512 hidden units, respectively. This allowed for larger feature map coverage for normalization in earlier layers, while smaller windows sufficed for deeper layers due to their larger intrinsic receptive fields.

\subsubsection{Experimental configurations}
All networks were trained via backpropagation through stochastic gradient descent. On the CIFAR-10/100 dataset, we trained the models with the SGD optimizer \citep{pmlr-v28-sutskever13} with an initial learning rate of 0.1 and a Nesterov momentum of 0.9.
The learning rate was exponentially decayed with the number of epochs according to the following schedule: 
\begin{equation}
    lr(t) = lr(0)*(0.5^{\lceil t/lr\_drop \rceil})
\end{equation} where $t$ is the epoch number and $lr\_drop$ is the number of epochs for which the factor $\lceil t/lr\_drop \rceil$ stays constant. We used an $lr\_drop$ of 20 for the CIFAR datasets and 5 for the VOC dataset. The models were trained for 200 epochs on the CIFARs dataset. 

On the Imagenet dataset, we employed a two-staged learning rate schedule. In the first stage, the learning rate increased linearly from $10^{-5}$ to $10^{-3}$ in 3 epochs, and then a cosine-annealed decay schedule \citep{loshchilov2017sgdrstochasticgradientdescent} was applied, reducing the lr from $10^{-3}$ to $10^{-6}$ in the next 9 epochs, training the model for a total of 12 epochs. The SGD optimizer with momentum 0.9 was used in both phases. 

We initialized all values of the gating parameter vector $g$ to 0 for each layer in our LBIN scheme. This initialization ensured the models began in a pure batch-normalized state and we found that it provided the necessary stabilization during the early phases of training. As the training progresses, the gating parameter $g$ adjusts itself for each feature to interpolate between local and global statistics. After each gradient descent step, we clipped the gate parameters $g$ to be between 0 and 1 to maintain their state as normalized weighting parameters.

The Faster-RCNN model on the Pascal-VOC dataset was trained with an SGD optimizer for 6 epochs (with a $lr$ of $10^{-3}$ for the first 5 epochs and then with a learning rate of $10^{-4}$ for the next 1 epoch). 

We trained the model using an RPN (Region Proposal Network) over a minibatch \citep{ren2015faster} of 156 anchors per image, with a 1:1 ratio of positive anchors (IoU or intersection over union $\geq$ 0.7) and negative anchors (IoU$\leq0.3$). The first two blocks of the VGG-16 backbone of the detector were kept frozen to retain low-level transferable features learned from ImageNet. 
During inference, the first 6000 anchors with the highest objectness score were first sampled. Then, non-max suppression (NMS) with 0.7 threshold was applied, after which only 300 top-scoring anchors were kept. During the evaluation phase, a 0.05 score threshold (not used during training) was used to filter out low-confidence predictions, maximize recall, and calculate $mAP@0.5:0.95$.

The results of these experiments for the different normalization schemes are illustrated in Tables 2 and 3 for the CIFAR datasets and in Table 4 for the Pascal-VOC dataset. The metric used to measure the robustness of the models and the procedure for generating the different image corruptions are explained in the following section.

\subsection{Evaluating robustness to common image perturbations}
We evaluated the robustness of the different normalization methods using 10 different corruption types from the CIFAR-10-C dataset \citep{hendrycksbenchmarking}. Models were trained on the clean dataset, and then their resilience was assessed by measuring performance on test sets perturbed by different corruptions such as \emph{Gaussian}, \emph{shot}, and \emph{impulse noise}, \emph{zoom}, \emph{defocus}, and \emph{glass blurs}, \emph{Contrast} and \emph{Brightness shifts}, \emph{pixelation}, and \emph{fog}. 

To quantify robustness across different distortions, we evaluated the mean corruption error (mCE). For each type of corruption, we first computed the average corruption error relative to a baseline model ($CE_c^f$):
\begin{equation}
CE_c^{f} = \frac{\sum_{s=1}^5 E_{s,c}^{f}}{\sum_{s=1}^5 E_{s,c}^{VGG-base}}
\end{equation} 
where $E_{s,c}^f$ represents the error under corruption $c$ at the severity level $s=\{1,2,3,4,5\}$ for model $f$. For the CIFAR-10 dataset, the baseline model is VGG-16 trained with standard batch normalization, whereas in the case of the Pascal VOC dataset, it is the Faster-RCNN model with VGG-16 backbone trained without normalization. 

Here, the error of the classifier on the CIFAR datasets $E_{s,c}^f = 1-(Accuracy_{s,c}^f/100)$ ($Accuracy_{s,c}$ being the top-1 accuracy of the model $f$ under corruption $c$ of severity $s$) and the error of the object detector on VOC 2007 = $1-mAP_{s,c}^f$. Thus, based on this formula, a more robust model will have a lower error value relative to the baseline VGG-16 model, and its $CE_{c}^{f}$ will be lower. Finally, we take the average of these relative corruption errors over all the different corruptions to obtain the mean corruption error $mCE$

\begin{equation*}
    mCE = \frac{\sum_{c=1}^C CE_{c}^{f}}{C}
\end{equation*}
Finally, this $mCE$ provides a measure of the robustness of each model. A model that is more robust under different perturbations will have a lower value of this $mCE$.

The accuracy of different normalization schemes under corruptions with severity level 4 is compared in Table 2, while the Corruption Error and the mean Corruption Error (mCE) for the different schemes are compared in Table 3 for the CIFAR datasets. The corruption errors $(CE_c^f)$ and the mean corruption error  (mCE) on the Pascal VOC 2007 dataset of these normalization schemes is reported in Table 4. 

\textbf{Adversarial perturbations}

We also evaluated the resilience of the LBIN normalization scheme under different adversarial attacks to compare its robustness with existing normalization methods. To thoroughly gauge the robustness of each model, we subjected the model to three distinct types of attacks of varying intensities, the $FGSM$ (Fast Gradient Sign Method) \citep{goodfellow2015explainingharnessingadversarialexamples}, $PGD$ (Projected Gradient Descent) \citep{madry2017towards}, and $C\&W$ (Carlini \& Wagner) \citep{carlini2017evaluatingrobustnessneuralnetworks} attacks of different magnitudes.

On the CIFAR-10 dataset, we applied FGSM attacks at 4 perturbation levels $\epsilon \in \{0.02, 0.03, 0.04,0.06\}$, respectively. On the same dataset, the PGD attacks were applied with perturbation levels $\epsilon \in \{0.02, 0.03, 0.04, 0.05\}$, with a step size of $\epsilon/4$ and the number of steps=10. The $C\&W$ attack was applied for 30 and 100 iterations at regularization parameters $c=10,15$ that were selected after hyperparameter tuning.  

On the CIFAR-100 dataset, the FGSM attacks were applied with $\epsilon \in \{0.005, 0.01, 0.02, 0.03\}$ and the PGD attacks were applied with these same epsilons. The $C\&W$ attack was applied for 30 and 100 iterations at regularization parameters $c=1,10$ that were selected after hyperparameter tuning. Table 5 describes the performance of VGG-16 trained with different normalization schemes under different adversarial attacks on the CIFAR-10 dataset while Table 6 reports it for the CIFAR-100 dataset. 
 
\section{Results}
In this section, we evaluate the performance and robustness of our proposed Local Block Instance Normalization (LBIN) against standard Batch Normalization (BN), Group Normalization (GN), Instance Normalization (IN), and Batch Instance Normalization (BIN) baselines. In Table 1, we first give a comparison of the performance of different models on the clean test sets of the CIFAR-10/100, ImageNet, and VOC-2007 datasets, respectively. 

In Table 2, we compared the performance of each normalization scheme on test images distorted with 10 different corruptions of severity level 4 (except Impulse Noise and Defocus Blur, which were tested at severity level 3) taken from the CIFAR-10-C benchmark on CIFAR 10 and 100. The robustness of each method was compared using the corruption errors ($CE_c^f$) and the mean corruption error (mCE) in Table 3. Similarly, Tables 4 and 5 compare the accuracy and mCE of the different normalization methods on Faster-RCNN model with a VGG-16 backbone. 

The results of Table 1 demonstrate that our model outperformed the BN and BIN schemes on the CIFAR-100 and ImageNet datasets and the BIN on CIFAR-10 dataset. This demonstrates the enhanced generalization ability of our LBIN scheme compared to BN and BIN methods.

\begin{table*}
    \centering
    \resizebox{\textwidth}{!}{
    \begin{tabular}{|c|c|c|c|c|}
        \hline
        Model & CIFAR-10 & CIFAR-100 & ImageNet & VOC 2007\\
        \hline
        BN & 93.79 & 69.54 & 69.48 & 62.97 \\
        BIN & 93.12  & 72.73 & 69.52 & 63.16\\
        LBIN & \textbf{93.24} & \textbf{73.00} & \textbf{69.59} & \textbf{64.16}\\
        \hline
    \end{tabular}}
    \caption{Top 1 accuracy (\%) on CIFAR-10,100 and ImageNet datasets evaluated with VGG-16 and Resnet-18 respectively under different normalization schemes. Also reported are the mean average precision (mAP) of the Faster-RCNN detector trained with VGG-16 under different normalization schemes.}.
    \label{tab:LocationEncoderVGG}
\end{table*}

\begin{table*}
    \centering
    \resizebox{\textwidth}{!}{
    \begin{tabular}{|c|c|c|cccccccccc|}
        \hline
        Dataset & Model & Accuracy (Original Images) & \multicolumn{10}{c|}{Accuracy (perturbed)}\\
        \hline
        & & & Gaussian noise & Shot & Impulse & Zoom & Contrast & Brightness & Defocus & Pixelate & Glass & Fog\\
        \hline
        & BN & 93.79  & 33.52 & 10.41 & 11.58 & 80.53 & 17.77 & 84.89 & 16.20 & 28.58 & 12.39 & 71.13\\
        & IN & 92.47  & 66.29 & 11.70 & 26.87 & 85.97 & 83.76 & 87.44 & 24.25 & 38.76 & 17.52 & 89.36\\
        CIFAR-10 & GN & 93.26  & 65.53 & 13.22 & 34.03 & 84.56 & 51.34 & 86.11 & 21.28 & 28.83 & 13.55 & 85.18\\
        & BIN & 93.12  & \textbf{84.86} & \textbf{41.96} & \textbf{64.3} & 89.78 & 91.18 & 88.78 & 39.92 & \textbf{59.46} & 30.97 & 90.80\\
        & LBIN & 93.24 & 84.3 & 41.68 & 59.92 & \textbf{89.59} & \textbf{92.38} & \textbf{89.37} & \textbf{50.17} & 58.44 & \textbf{33.0} & \textbf{92.57}\\
        \hline
        & BN & 69.54  & 1.30 & 1.26 & 3.93 & 19.32 & 2.16 & 48.87 & 2.38 & 6.37 & 1.38 & 27.55\\
        & IN & 70.00  & 1.00 & 1.01 & 1.07 & 51.94 & 4.58 & 50.23 & 2.86 & 7.77 & 1.22 & 28.06\\
        CIFAR-100 & GN & 71.09  & 3.46 & 3.08 & 7.16 & 56.69 & 9.00 & 53.81 & 4.10 & 12.10 & 2.18 & 46.95\\
         & BIN & 72.73 & \textbf{21.11} & 17.15 & \textbf{34.02} & 66.08 & 66.08 & \textbf{62.71} & 19.47 & \textbf{34.68} & 7.12 & 67.52\\
        & LBIN & \textbf{73.00} & 20.69 & \textbf{17.29} & 31.36 & \textbf{66.48} & \textbf{68.78} & 62.59 & \textbf{24.36} & 33.05 & \textbf{7.98} & \textbf{70.97}\\
        \hline
    \end{tabular}}
    \caption{Comparison of the performance of our LBIN normalized VGG model with that of the regular batch normalized variant on various CIFAR-10C corruptions of severity level 4 (with Impulse noise and Defocus blur at severity level 3).}.
    \label{tab:LocationEncoderVGG}
\end{table*}

\begin{figure*}
    \centering
    \begin{subfigure}{0.25\textwidth}
    \centering    \includegraphics[width=4cm,height=4.5cm]{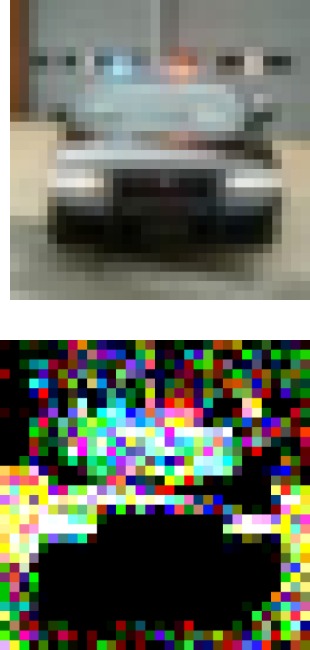}
        \caption{Car, original and shot noised (seveirty=1) \newline LBIN prediction: \textbf{Car} \newline BIN prediction: Ship \newline BN prediction: Frog}
    \end{subfigure}\hfill
    \begin{subfigure}{0.25\textwidth}
        \centering
        \includegraphics[width=4cm,height=4cm]{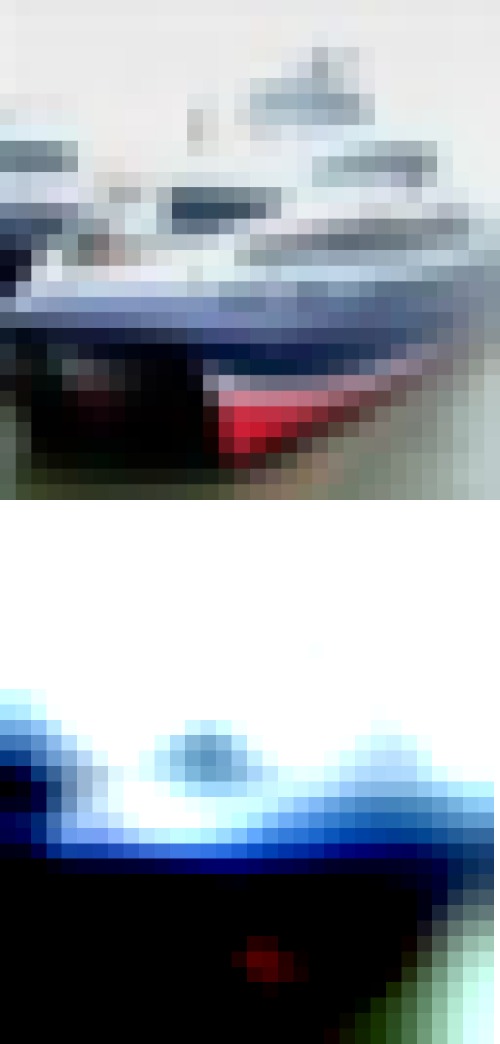}
        \caption{Ship, original and defocus blurred \newline(severity=1)\newline LBIN prediction: \textbf{Ship} \newline BIN prediction: Airplane \newline BN prediction: Airplane}
    \end{subfigure}\hfill
    \begin{subfigure}{0.25\textwidth}
        \centering
        \includegraphics[width=4cm,height=4cm]{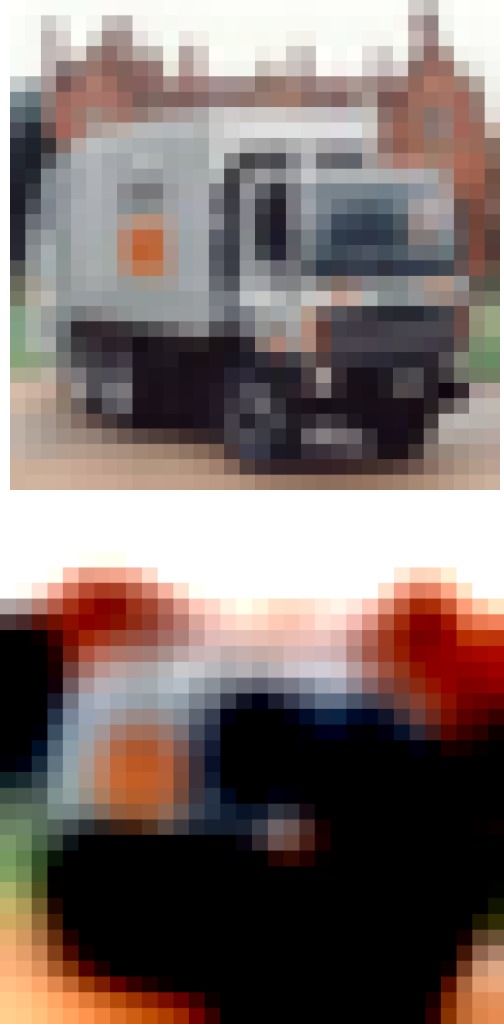}
        \caption{Truck, original and defocus \newline blurred (severity=1) \newline LBIN prediction: \textbf{Truck} \newline BIN prediction: Dog \newline BN prediction: Dog}
    \end{subfigure}\hfill
    \begin{subfigure}{0.25\textwidth}
        \centering
        \includegraphics[width=4cm,height=4cm]{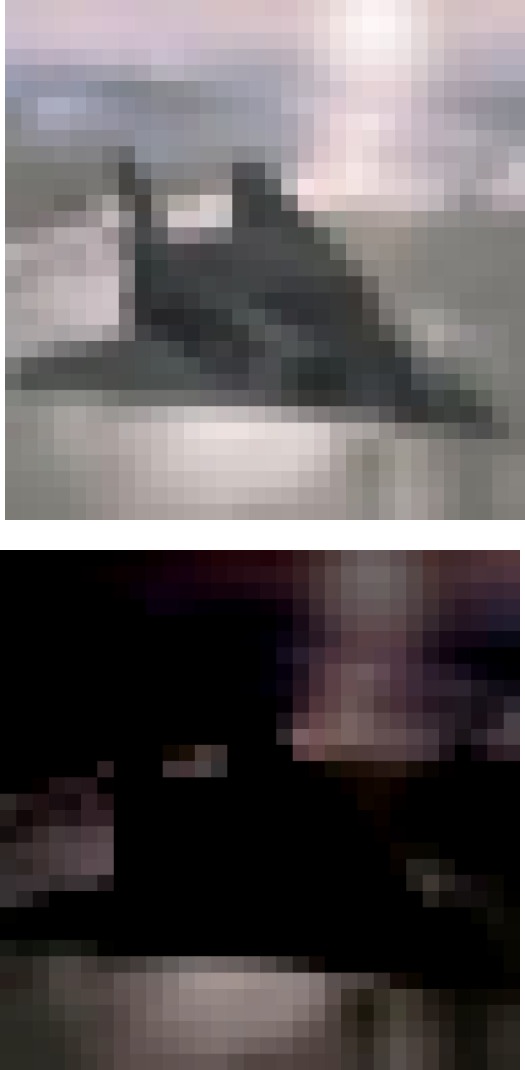}
        \caption{Airplane, original and fog blurred (severity=2) \newline LBIN prediction: \textbf{Airplane} \newline BIN prediction: Ship \newline BN prediction: Ship}
    \end{subfigure}
    \caption{A set of images, along with their corrupted versions underneath them are shown here along with the predictions of a VGG-16 model trained with different normalization schemes. The image (a) shows a car with its shot-noised version (severity level=1), (b) and (c) show a ship and a truck with their defocus-blurred versions (severity=1) respectively, and (d) shows an airplane and its fog-blurred version. The predictions of the VGG-16 models with the different normalization schemes are compared below them with our LBIN scheme correctly identifying all of them, whereas the BIN and BN methods mispredict them. For instance, our LBIN correctly identifies the first image as a car despite heavy noise, while LBIN and BN predict it as a ship and a frog, respectively. While our model also predicts the blurred version of the ship in (b), whereas the other model misrepresents it as an airplane.}
\end{figure*}

\begin{figure*}
    \centering
    \begin{subfigure}{0.5\textwidth}
        \centering
        \includegraphics[width=6cm,height=4cm]{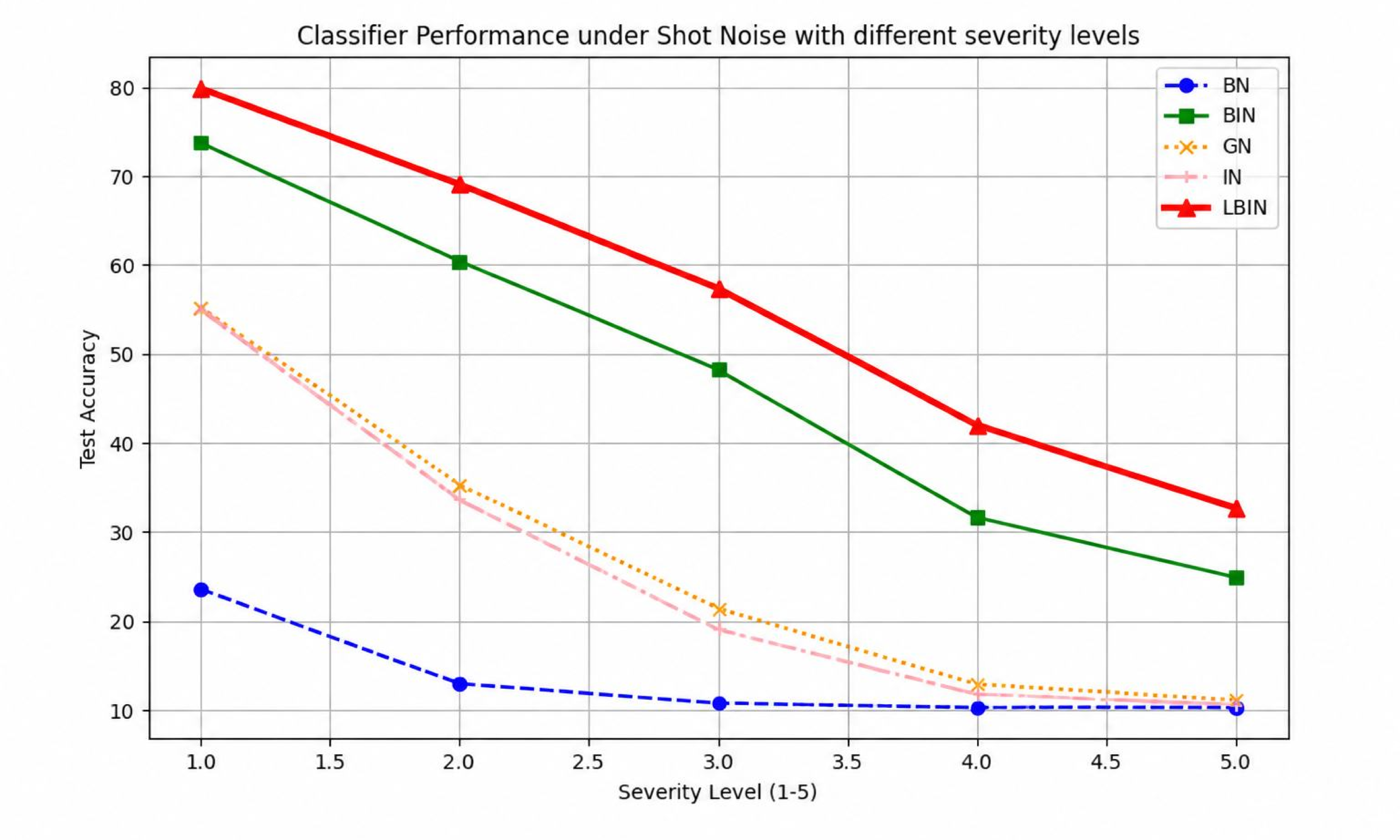}
        \caption{Accuracy of different normalization schemes under shot noise (severity 1-5)}
    \end{subfigure}%
    ~
    \begin{subfigure}{0.5\textwidth}
        \centering
        \includegraphics[width=6cm,height=4cm]{Figure_6_b_.pdf}
        \caption{Accuracy of different normalization schemes under defocus blur (severity 1-5)}
    \end{subfigure}
    \begin{subfigure}{0.5\textwidth}
        \centering
        \includegraphics[width=6cm,height=4cm]{Figure_6_c_.pdf}
        \caption{Accuracy of different normalization schemes under Fog blur (severity 1-5)}
    \end{subfigure}%
    ~
    \begin{subfigure}{0.5\textwidth}
        \centering
        \includegraphics[width=6cm,height=4cm]{Figure_6_d_.pdf}
        \caption{Accuracy of different normalization schemes under Impulse Noise (severity 1-5).}
    \end{subfigure}
    \caption{The subfigures in (a), (b), (c), and (d) show the accuracy of a VGG-16 model normalized with our LBIN (red), BIN (green), GN (orange), IN (pink), and BN (blue) under shot noise, defocus blur, fog blur, and impulse noise of different severity levels, respectively on the CIFAR-10 dataset.}
\end{figure*}

\subsection{Comparative analysis of robustness against different corruptions}
This section assesses and compares the robustness of different normalization schemes under common image corruptions and adversarial perturbations. We conducted a systematic evaluation of 5 different severity levels of each image corruption, providing a detailed comparative analysis of the $CE_{c}^f$ for different corruptions, $mCE$, and the top-1 accuracy under each corruption $c$ for all datasets. 
Tables 2-4 compare the performance of the VGG-16 model, normalized using different methods, under 10 different corruptions used in the CIFAR-10-C. These corruptions included \emph{Gaussian noise, Shot noise, Impulse noise, zoom blur, defocus blur, glass blur, pixelation, brightness, contrast shifts}, and \emph{fog}.

\begin{table*}
    \centering
    \resizebox{\textwidth}{!}{
    \begin{tabular}{|c|c|cccccccccc|c|}
        \hline
        Dataset & Model &  \multicolumn{10}{c|}{CE} & mCE\\
        \hline
        & & Gaussian noise & Shot & Impulse & Zoom & Contrast & Brightness & Defocus & Pixelate & Glass & Fog &\\
        \hline
        & IN &  58.74 & 85.78 & 81.62 & 77.4 & 26.77 & 86.99 & 82.72 & 81.1 & 88.28 & 39.8 & 70.92\\
        & GN &  58.65 & 84.23 & 77.8 & 82.61 & 63.82 & 91.92 & 89.97 & 100.3 & 95.6 & 50.99 & 79.58\\
        CIFAR-10 & BIN &  \textbf{29.2} & \textbf{50.03} & \textbf{48.57} & \textbf{58.69} & 15.55 & 77.34 & 64.4 & \textbf{49.76} & 76.77 & 26.04 & 49.63\\
        & LBIN &  31.1 & 50.84 & 52.3 & 60.37 & \textbf{13.77} & \textbf{75.99} & \textbf{55.87} & 50.55 & \textbf{74.6} & \textbf{24.16} & \textbf{48.9}\\
        \hline
        & IN & 101.32 & 101.35 & 100.7 & 104.46 & 98.94 & 97.97 & 99.54 & 97.30 & 100.2 & 97.33 & 99.91\\
        & GN & 95.93 & 96.39 & 94.45 & 95.52 & 89.32 & 92.16 & 97.66 & 92.10 & 98.58 & 82.26 & 93.43\\
        CIFAR-100 & BIN &  \textbf{70.19} & \textbf{73.25} & \textbf{70.65} & 78.27 & 39.98 & 77.91 & 78.115 & \textbf{63.89} & 90.48 & 45.27 & 68.80\\
        & LBIN &  71.15 & 73.90 & 74.435 & \textbf{77.40} & \textbf{37.48} & \textbf{77.78} & \textbf{74.58} & 64.56 & \textbf{89.61} & \textbf{42.93} & \textbf{68.38}\\
        \hline
    \end{tabular}}
    \caption{Comparison of the mean corruption error (mCE) of the VGG-16 model normalized with BIN and our LBIN, with a Batch Normalized VGG-16 as baseline, on several corruptions sampled from the CIFAR-10-C and CIFAR-100-C dataset.}
    \label{tab:LocationEncoderVGG}
\end{table*}

\begin{table*}
    \centering
    \resizebox{\textwidth}{!}{
    \begin{tabular}{|c|c|c|cccccccccc|c|}
        \hline
        Dataset & Model  & mAP & \multicolumn{10}{c|}{CE} & {mCE}\\
        \hline
        & & & Gaussian noise & Shot & Impulse & Zoom & Contrast & Brightness & Defocus & Pixelate & Glass & Fog & \\
        \hline
        & BN & 62.97 & 126.56 & 127.79 & 127.18 & 113.22 & 124.31 & 117.92 & 129.18 & 112.4 & 108.65 & 139.8 & 122.7\\
        & GN & \textbf{64.26} & 99.80 & 98.36 & 99.12 & 101.75 & 65.25 & 101.74 & \textbf{102.86} & 109.54 & \textbf{103.34} & 102.94 & 98.47\\
        VOC2007 & IN & 61.71 & \textbf{98.74} & 97.01 & \textbf{96.25} & 101.15 & 62.64 & \textbf{100.56} & \textit{105.85} & 94.33 & 103.65 & 100.77 & \textbf{96.95}\\
        & BIN & 63.16 & 99.12 & 97.83 & 98.80 & 104.23 & \textbf{62.16} & 104.49 & \textit{110.48} & \textbf{88.27} & 105.43 & 107.92 & 97.87\\
        & LBIN & \textbf{64.16} & 99.1 & \textbf{95.4} & \textbf{96.9} & \textbf{101.27} & 64.53 & 107.6 & \textbf{104.06} & 94.8 & 106.73 & \textbf{100.2} & \textbf{97.05}\\
        \hline
    \end{tabular}}
    \caption{Comparison of the mean corruption error (mCE) and corruption error (CE) corresponding to different perturbations of a Faster-RCNN trained with VGG-16 backbone with different normalization methods against our Local Block Instance Normalization method}.
    \label{tab:LocationEncoderVGG}
\end{table*}

\subsubsection{Common Image Corruptions}

The results of different experiments demonstrated the superior robustness of our LBIN-normalized VGG model under common image corruptions compared to Batch-Normalization (BN), Group Normalization (GN), Instance Normalization (IN), and Batch Instance Normalization (BIN) schemes.

\subsubsubsection{Robustness evaluation on CIFAR-10 dataset}
 
Although all models perform similarly on clean data $(\approx 93\%)$, their resilience diverges sharply on corrupted data, as observed in Table 2. We now discuss the performance degradation of each normalization method under different types of corruptions with severity level 4 (unless otherwise specified).
 
\textbf{Noise Robustness:} On CIFAR-10 under high-intensity  Gaussian and Impulse noise of severity levels 4 \& 3, the performance of the batch-normalized VGG-16 model collapsed to 33.52\% and 10\%, and that of GN and IN also decreased significantly, while our LBIN maintained higher accuracies of 84.3\% and 59.92\%, although it was outperformed slightly by BIN on these corruptions. LBIN also had a lower overall corruption error ($CE_c^f$) on these corruptions than BN, GN, and IN, but was outperformed by BIN.

\textbf{Structural and Weather Corruptions:} The performance drop is even more evident under contrast shifts and blurs. Under a strong contrast change of severity level 4, the BN variant suffered a catastrophic drop in accuracy to 15.82\%, while GN and IN also suffered accuracy drops to 51.34\% and 83.76\%. On the other hand, LBIN maintained a high accuracy of 92.38\%, outperforming even BIN, which achieved 91.18\% under contrast shift. Moreover, the $CE_c^f$ of LBIN across all severity levels was the lowest under contrast and brightness shifts among all normalization schemes.  

On stronger non-uniform corruptions such as defocus-blur and fog, the batch-normalized VGG-16 model suffered drops to 16.2\% and 71.13\%, respectively. GN and IN were more robust than BN on these corruptions, with IN achieving higher accuracies (24.25\% and 89.36\%, respectively) than GN on both of these corruptions. Although BIN demonstrated significantly greater robustness, dropping to only 39.92\% and 90.80\% on these respective corruptions, our LBIN normalized model exhibited the greatest robustness, achieving 50.17\% (defocus blur) and 92.57\% (fog), respectively. Furthermore, our LBIN model had the lowest $CE_c^f$ under defocus/glass blur and fog, compared to all other normalization schemes (IN, GN, BN, and BIN).

Quantitatively, as shown in Table 3, LBIN demonstrated superior robustness compared to BIN on 5 out of 10 corruptions and was more robust to IN, GN, and BN on all of the corruptions. Moreover, even under corruptions where BIN had a lower CE than LBIN, the difference was marginal. Both GN and IN had higher $mCEs$ of $\textbf{79.58}$ and $\textbf{70.92}$ (with respect to a batch normalized VGG-16 baseline) compared to BIN and our LBIN. LBIN had a lower $mCE$ of \textbf{48.9} compared to  BIN's \textbf{49.63} (a decrease of 0.73) on the CIFAR-10 dataset, evaluated relative to a Batch Normalized VGG-16 baseline model. Its mCE of 48.9 with respect to the Batch Normalized baseline implied that LBIN had a 48.9\% mCE of the Batch Normalized variant, or a (100-48.9)\% = \textbf{51.1\%} smaller mCE compared to its Batch Normalized counterpart. These results demonstrate the superior robustness of LBIN to common image corruptions compared to BN, IN, GN, and even the state-of-the-art BIN normalization scheme.  

\subsubsubsection{Generalization to CIFAR-100 dataset.}

The robustness of LBIN was further validated on the CIFAR-100 dataset.
\newline \textbf{Photometric shifts:} Under \emph{fog}, \emph{brightness}, and \emph{contrast shifts} of severity level 3, our LBIN-normalized model suffered only $2.7\%$, $14.2\%$, and $5.78\%$ accuracy drops, respectively, while the BIN model suffered greater performance degradation, with percentage drops of $7.16\%$, $13.77\%$, and $9.14\%$, on the respective corruptions.  On the other hand, the batch-normalized model suffered a near-total failure, with significant drops of $60.53\%$, $29.72\%$, and $96.8\%$, respectively, and both GN and IN also suffered significant drops under both corruptions. The fact that our LBIN had the lowest $CE_c^f$ under all of these 3 corruptions among all normalization schemes demonstrates the superior resilience of LBIN under photometric shifts. 

\textbf{Blur resistance:} Furthermore, our LBIN-normalized variant showed greater resilience to image blurs. For instance, on zoom and defocus blur (severity levels 4 and 3), our LBIN yielded the lowest drops of \textbf{8.93\%} and \textbf{66.63\%}, whereas the BIN variant suffered drops of 9.12\% and 73.22\%, respectively. Meanwhile, BN suffered significant drops of \textbf{72.21\%} and \textbf{96.57\%}, respectively. The GN and IN, although less robust than our LBIN, suffered more modest drops on these corruptions compared to BN, with IN dropping by 25.8\% and 95.9\%, respectively, while GN dropped by 20.27\% and 94.23\%, respectively. Additionally, our LBIN had the lowest $CE_c^f$ on all three blurs (glass, defocus, zoom) among all the normalization schemes.

\textbf{Noise Robustness}: As in the case of the CIFAR-10 dataset, our LBIN outperformed BN, IN, and GN under \emph{gaussian, shot,} and \emph{impulse} noise under severity levels 4 and 3 by a significant margin. It also outperformed BIN under Impulse noise of level 3. This resulted in lower corruption errors $(CE_c^f)$ of LBIN compared to BN, IN, and GN, although it was outperformed by BIN. 

Overall, LBIN achieved a lower corruption error ($CE_c^f$) across all severity levels ($CE_{c}^{f}$) compared to that of BIN on 6 out of 10 corruptions (Table 3). Meanwhile, it achieved a lower $CE_c^f$ than both GN and IN on all 10 corruptions. This demonstrates LBIN's greater robustness under a more diverse set of corruptions. The lower $mCE$=\textbf{68.38} of LBIN compared to that of the BIN variant ($mCE=\textbf{68.80}$), as well as other normalization schemes, established its superior robustness under diverse and difficult image corruptions even on the more complex CIFAR-100 dataset.

\subsubsubsection{Robustness Evaluation for Object Detection.}

We extended our evaluation to the object detection task as well on the Pascal VOC 2007 dataset, using the Faster-RCNN framework. Object detectors are highly sensitive to image distortions, which can disrupt both region proposal and classification. As summarized in Table 4, our LBIN normalized Faster-RCNN model is more robust to image corruptions than the Batch-Normalized variant under all image perturbations, the Group-Normalized variant on most corruptions, and even the Batch-Instance Normalized variant on several corruptions. Although more robust than our LBIN, the instance-normalized (IN) detector achieved the lowest mean average precision (mAP) on this dataset.

\textbf{Resilience to noise perturbations}. Under Impulse noise, the LBIN maintained a Corruption error $CE$ (Corruption Error) of \textbf{96.9}, significantly lower compared to that of the BN variant's \textbf{127.18}, which indicated a failure to generalize far beyond the baseline. While the GN and BIN variants showed improved resilience with CEs of \textbf{99.12} and \textbf{98.8}, they still lagged behind LBIN. Although the IN model had a similar $CE$ on this perturbation (\textbf{96.25}), its mAP score was much worse than LBIN. 

Our LBIN model emerged as the most robust under shot noise, achieving the lowest CE of \textbf{95.4}, drastically surpassing the performance of the brittle BN baseline with a high CE of \textbf{127.79}, the GN with a higher $CE=\textbf{98.36}$, as well as the BIN and even the IN models (\textbf{97.83} \& \textbf{97.01} CE), by  almost 2 mCE units. 

\textbf{Brightness and contrast shifts:} Beyond additive noise, LBIN also showed greater robustness to brightness and contrast distortions. Although BIN and IN had a slight edge over LBIN under brightness and contrast shifts, LBIN demonstrated a CE of \textbf{107.6} and \textbf{64.53} under the respective corruptions, significantly outperforming the Batch-Normalized detector with drastically higher $CEs$ \textbf{117.92} and \textbf{124.31}, respectively, as well as the Group-Normalized detector under contrast shifts.   

\textbf{Non-linear Image Perturbations} On other highly non-uniform perturbations including Defocus, zoom, and Glass blurs, pixelation, and Fog, our LBIN model emerged as more robust compared to the Batch-normalized and Batch-Instance Normalized variants, except for the pixelation and glass blur distortion, where the BIN variant was slightly more robust than our LBIN model, although our method outperformed the BN variant under this perturbation. Although the GN and IN outperformed our LBIN on Defocus Blur and Glass blur, our model outperformed both under Fog distortion, emerging as the most robust choice under limited visibility weather conditions. 

The efficacy of our normalization scheme is best captured by its lowest mCE of \textbf{97.05} across all 10 image corruptions, second only to the IN variant, which had a mCE of \textbf{96.95}. Although the IN variant had a slightly lower mCE than our LBIN, it had the lowest mean average precision (mAP) among all the models.  Meanwhile, the BIN and GN variants had higher mCEs of \textbf{97.87} of \textbf{98.47} compared to LBIN, and the batch-normalized model had the worst mCE of \textbf{122.7}. These results underscore the resilience of LBIN normalized object-detectors in challenging, real-world scenarios, addressing the non-robust and brittle nature of other normalization schemes such as BN. By reducing the mCE to \textbf{97.05} while maintaining good performance, LBIN addresses the inherent sensitivity of Faster R-CNN to real-world corruptions, making it a more viable candidate for deployment in unpredictable environments like autonomous driving or outdoor surveillance.

\subsubsection{Adversarial Perturbations}
To evaluate the resilience of our proposed method, we subjected various normalization methods to diverse and rigorous adversarial attacks. The experimental results on CIFAR datasets, summarized in Tables 6 and 7, consistently demonstrate that the LBIN-normalized VGG model exhibits superior adversarial robustness compared to its Batch Normalization (BN) counterpart.

For instance, on the CIFAR-10 dataset, our LBIN variant showed remarkable resilience under FGSM attacks. At a step size of $\epsilon$ = 0.03, the batch-normalized model's accuracy plummeted from 93.79\% to 41.79\%, whereas our LBIN variant maintained a much higher accuracy of 75.27\%, dropping only slightly from its 93.24\% baseline. Similar trends were observed at $\epsilon$ levels $0.02$ and $0.04$ respectively. The robustness gap became much more pronounced on the more complex CIFAR-100 dataset. Under the same attack with $\epsilon=0.03$, the batch-normalized variant suffered a drastic drop of 74.2\% (dropping from 69.54\% to just 17.94\%), while our LBIN normalized model demonstrated much greater resilience, suffering a smaller drop of 37\% in accuracy (from 73\% to 45.74\%).

Moreover, our LBIN model also demonstrated superior robustness over BN under the adaptive Projected Gradient Descent (PGD) attack with different severity levels. On the CIFAR-10 dataset, under a PGD attack with step size $\epsilon = 0.03$ and $10$ iterations, the accuracy of the BN normalized model degraded to 21.49\%, whereas that of our LBIN variant dropped only to 50.63\% from a similar clean accuracy, demonstrating its stronger robustness. Under the same attack with $\epsilon = 0.02$ and $0.04$, the accuracy of the LBIN variant dropped from 93\% to 65.43\% and 50.63\%, while that of the BN normalized variant dropped significantly from 93\% to 44.36\% and 10.69\%, respectively.  Similar trends were observed for this attack on the CIFAR-100 dataset, where the LBIN normalized model suffered lower accuracy drops of 41\% and 56\% under PGD attack with $\epsilon= 0.02$ and $0.03$, compared to the Batch normalized variant that suffered greater drops of 65\% and 76\%, respectively. 

Finally, our LBIN model also exhibited superior robustness under Carlini and Wagner ($C\&W$) attack compared to the other normalization methods. Under a $C\&W$ attack ran for 30 and 100 iterations at $c=10$, our model's accuracy dropped to $69.9\%$ and $43\%$ from $94\%$ on a subset of 150 samples, whereas the BN normalized model suffered degradations to $62\%$ and $36\%$ from a $92\%$ baseline. This gap was even more pronounced under an attack with $c=15$, where our model's accuracy dropped to $69\%$ and $64\%$, whereas that of the BN variant dropped significantly to $54\%$ and $52\%$, respectively. Similar trends were observed in the case of the CIFAR-100 dataset, where our LBIN model again outperformed the BN variant under $C\&W$ attack with 30 and 100 iterations across different $c$ values. The results of these experiments demonstrate the superior resilience of LBIN to adversarial attacks compared to Batch normalization, making it a more reliable alternative in security-critical applications.

\begin{table*}[h]
    \centering
    \resizebox{\textwidth}{!}{
    \begin{tabular}{|c|c|cccc|c|cccc|}
        \hline
        Attack & \multicolumn{5}{c|}{BN} &\multicolumn{5}{c|}{LBIN}\\
        \hline
        & Unperturbed &$\epsilon$ = $0.02$ & $0.03$ & $0.04$ & $0.06$ & Unperturbed &$\epsilon$ = $0.02$ & $0.03$ & $0.04$ & $0.06$\\
        \hline
        FGSM & 93.79 &56.7 & 41.79 & 33.33 & 9.82 & 93.24 & 77.77 & \textbf{75.27} & \textbf{72.92} & \textbf{34.58}\\
        \hline
        & Unperturbed &$\epsilon$ = $0.02$ & $0.03$ & $0.04$ & $0.05$ & Unperturbed & $\epsilon$ = $0.02$ & $0.03$ & $0.04$ & $0.05$\\
        \hline 
        PGD($l_{\infty}$)& 93.79 & 44.36  & 21.49 & 10.69 & 24.12 & 93.24 & \textbf{65.43} & \textbf{50.63} & \textbf{38.18} & \textbf{42.34}\\
        \hline
        & & \multicolumn{2}{c|}{\textit{c}=10} &\multicolumn{2}{c|}{\textit{c}=15} & & \multicolumn{2}{c|}{\textit{c}=10} &\multicolumn{2}{c|}{\textit{c}=15}\\
        \hline 
        $C\&W$($l_{2}$) & Unperturbed & $\mathit{i}$ = $30$ & $100$ & $30$ & $100$ & Unperturbed &$\mathit{i}$ = $30$ & $100$ & $30$ & $100$\\
        \hline
        & 92 & 62 & 36.0 & 54.0 & 52 & 94 & \textbf{69.9} & \textbf{43.0} & \textbf{69.0} & \textbf{64}\\
        \hline
    
    \end{tabular}}
    \caption{Table illustrating the test accuracy of the LBIN and BN normalized VGG-16 models on the clean test set as well as the ones perturbed under different adversarial attacks on the CIFAR-10 \citep{krizhevsky2009learning} dataset. The results under FGSM and PGD attacks of varying intensity levels (given by $\epsilon$) are shown, whereas for the C\&W attacks, the results are shown for 2 values of constant ($c$) with different iterations $i$.}
\end{table*}

\begin{table*}[h]
    \centering
    \resizebox{\textwidth}{!}{
    \begin{tabular}{|c|c|cccc|c|cccc|}
        \hline
        Attack & \multicolumn{5}{c|}{BN} &\multicolumn{5}{c|}{LBIN}\\
        \hline
        & Unperturbed &$\epsilon$ = $0.005$ & $0.01$ & $0.02$ & $0.03$ & Unperturbed &$\epsilon$ = $0.005$ & $0.01$ & $0.02$ & $0.03$\\
        \hline
        FGSM & 69.54 & 53.69 & 40.45 & 25.59 & 17.94 & 73.00 & 57.89 & \textbf{53.05} & \textbf{48.74} & \textbf{45.74}\\
        \hline
        & Unperturbed &$\epsilon$ = $0.005$ & $0.01$ & $0.02$ & $0.03$ & Unperturbed & $\epsilon$ = $0.005$ & $0.01$ & $0.02$ & $0.03$\\
        \hline 
        PGD($l_{\infty}$)& 69.54 & 60.10 & 44.83 & 24.31 & 16.07 & 62.33 & \textbf{59.71} & \textbf{50.03} & \textbf{40.77} & \textbf{31.83}\\
        \hline
        & & \multicolumn{2}{c|}{\textit{c}=1} &\multicolumn{2}{c|}{\textit{c}=10} & & \multicolumn{2}{c|}{\textit{c}=1} &\multicolumn{2}{c|}{\textit{c}=10}\\
        \hline 
        $C\&W$($l_{2}$) & Unperturbed & $\mathit{i}$ = $30$ & $100$ & $30$ & $100$ & Unperturbed &$\mathit{i}$ = $30$ & $100$ & $30$ & $100$\\
        \hline
        & 76 & 30 & 32.0 & 33.0 & 31.0 & 58 & \textbf{43.0} & \textbf{42.0} & \textbf{43.0} & \textbf{43.0}\\
        \hline
    
    \end{tabular}}
    \caption{Table illustrating the test accuracy of the LBIN and BN normalized VGG-16 models on the clean test set as well as the ones perturbed under different adversarial attacks on the CIFAR-100 \citep{krizhevsky2009learning} dataset. The results under FGSM and PGD attacks of varying intensity levels (given by $\epsilon$) are shown, whereas for the C\&W attacks, the results are shown for 2 values of constant ($c$) with different iterations $i$.}
\end{table*}

\subsection{Ablation studies} 
In this section, we analyse the impact of varying the block size in the LBIN on the model's performance. For this, we train a VGG-16 model normalized with LBIN with block size $k=3,5,7$ and $9$ for 120 epochs starting at a learning rate of 0.1, halving it every 20 epochs. The performance of the model with the different values of $k$ is shown in Table 7.

\begin{table*}
    \centering
    
    \begin{tabular}{|c|c|}
        \hline
        Block size $(k)$ & Results\\
        \hline
        3 &  91.51\\
        \textbf{5} & \textbf{92.07}\\
        7 & 91.68\\
        9 & 91.33\\
        \hline
    \end{tabular}
    \caption{Comparison of the performance of the LBIN normalized VGG-16 model with different block sizes $(k)$.}
    \label{tab:LocationEncoderVGG}
\end{table*}

From the results in Table 7, we observe that while too small a block size hurts performance due to unreliable and noisy statistics, making the block size too large also hurts performance, since it starts coupling normalization statistics between very different and irrelevant locations. Thus, there is a sweet spot (which according to the Table, is around 5-6) at which we get the optimal results and a good trade-off between local and global normalization. This study helps us establish an ideal block size for optimal generalization.

\begin{table*}
    \centering
    
    \begin{tabular}{|c|c|}
        \hline
        Gate value $(g)$ & Accuracy\\
        \hline
        0 &  93.79\\
        0.5 & 92.01\\
        1 & 85.34\\
        \textbf{Learnt} & \textbf{93.24}\\
        \hline
    \end{tabular}
    \caption{Comparison of the performance of the LBIN normalized VGG-16 model with different block sizes $(k)$.}
    \label{tab:LocationEncoderVGG}
\end{table*}

\begin{figure*}
    \centering
    \begin{subfigure}{0.5\textwidth}
        \centering
        \includegraphics[width=8cm,height=6cm]{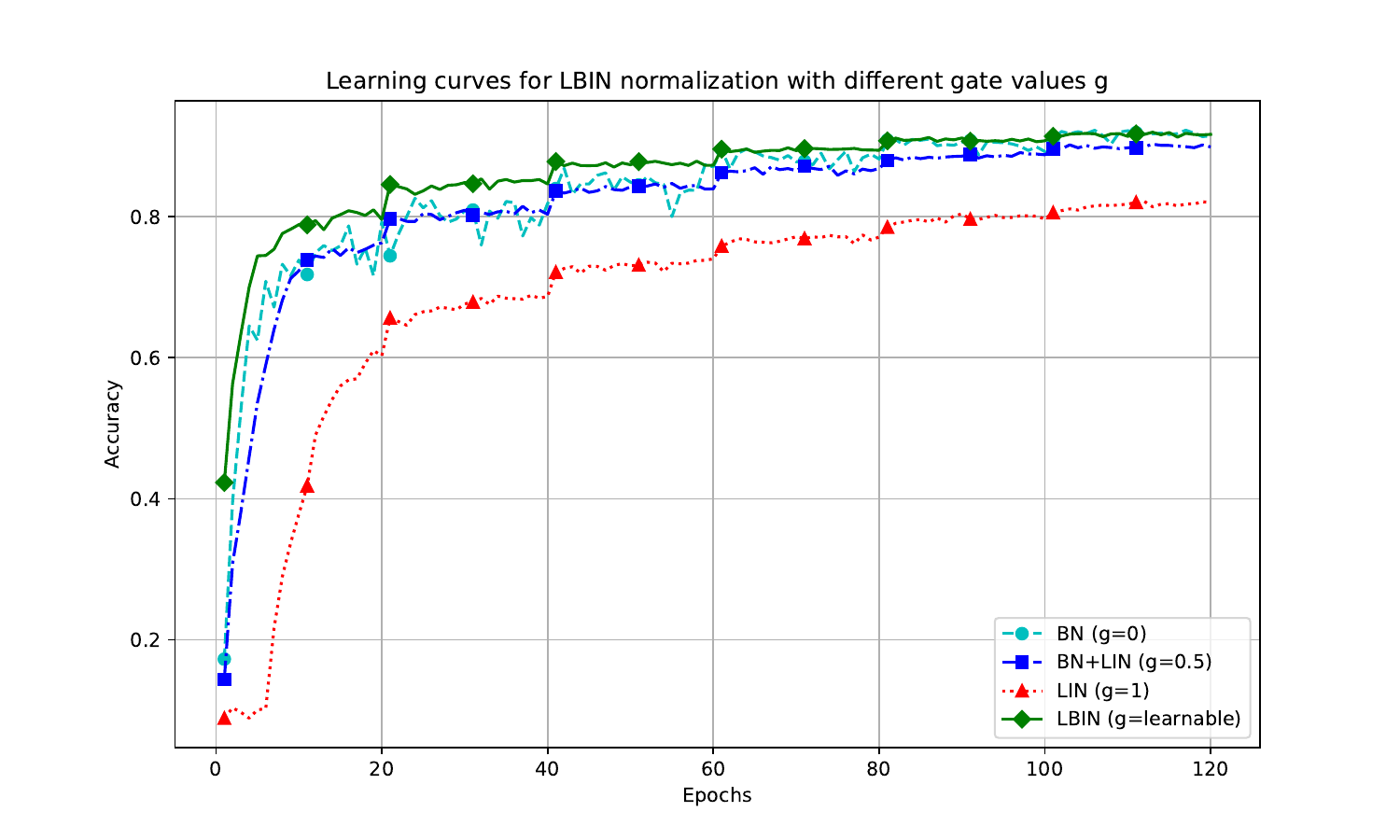}
        \caption{Visualization of the learning curves for LBIN with fixed settings of $g(=0,0.5,1)$ as well as for the scheme with learnable $g$.}
    \end{subfigure}%
    ~
    \begin{subfigure}{0.5\textwidth}
        \centering
        \includegraphics[width=8cm,height=6cm]{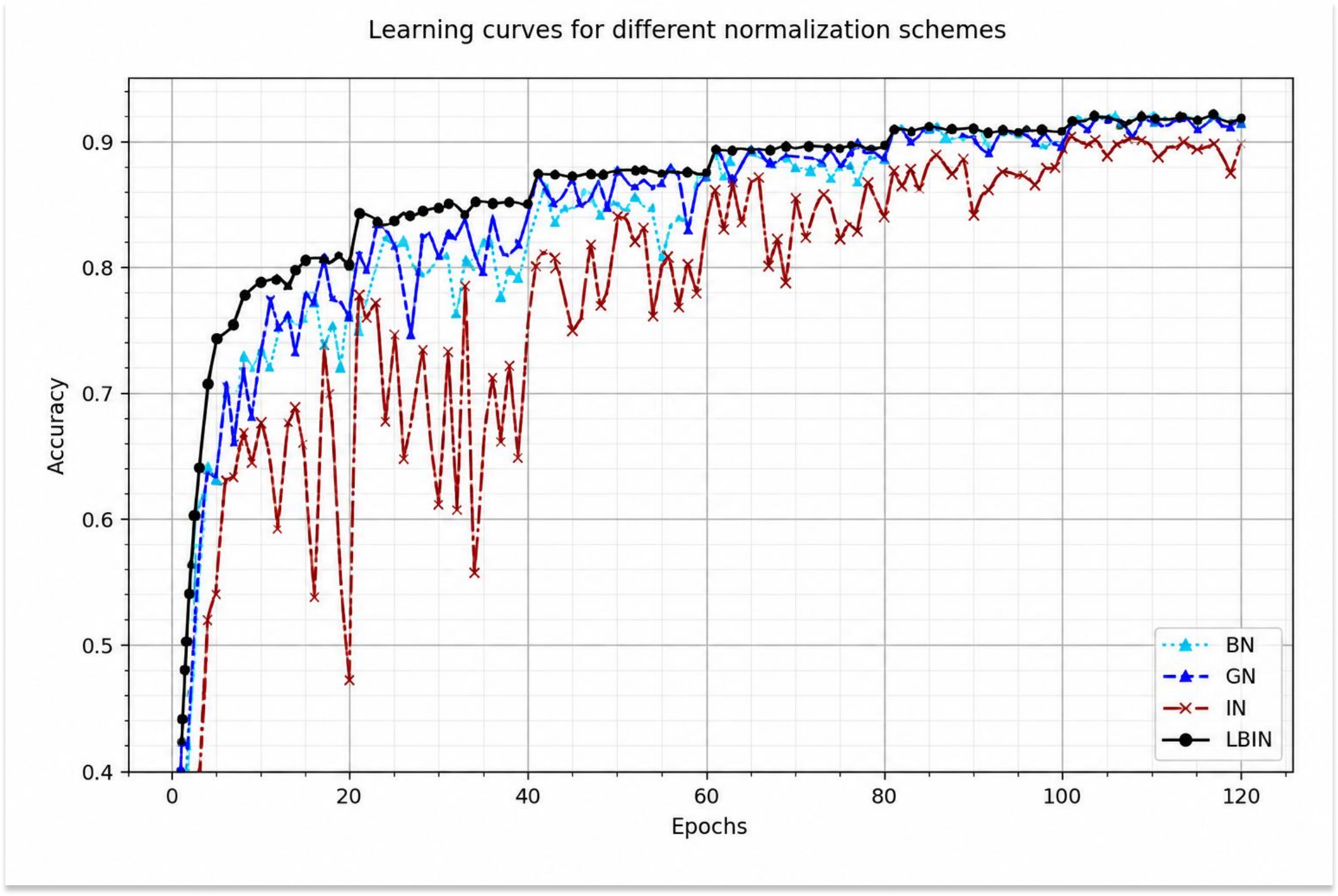}
        \caption{Visualization of the learning curve (Validation accuracy) for BN, IN, GN, and LBIN.}
    \end{subfigure}
    \caption{This figure illustrates learning curve for LBIN with different $g$ values (subfigure (a)) and compares the learning curve for BN, GN, IN, and LBIN in subfigure (b). From the figures, we can see that applying only instance normalization (local or global) leads to model with lower accuracy and higher variance and fluctuations in the accuracy as shown by the red curves in subfigures (a) and (b). On the other hand, the training curve for the other schemes shows higher performance and greater robustness with LBIN the most robust of all.}
\end{figure*}

Furthermore, we studied the impact of the gate parameters $g$ on the generalization capability of the models. For this, we manually set the gate parameters to 0, 0.5, and 1, switching from full Batch Normalization ($g=0$) to Batch Normalization + Local Instance Normalization with equal weights ($g=0.5$), to complete Local Instance Normalization ($\mathbf{g}=1$). The accuracy of our VGG-16 model corresponding to each of these modes is compared in Table 8, and the learning curves for the same are shown in Figure 7. From the table, we observe that while switching fully to Local Instance normalization ($g$=1) significantly degrades performance to 85\%, a static and equally weighted ensemble $(g=0.5)$ of both normalization methods provides only marginal improvements. The model achieves a peak performance of 93.24\% when the gating parameters are left fully learnable. This underscores the fact that while some style features are irrelevant and noisy and might require suppression ($g=1$), other structural features remain task-critical and necessitate a bias toward global normalization $(g=0)$ for better generalization. Consequently, this dynamic normalization scheme creates a more robust architecture by adaptively balancing feature invariance and discriminative power, outperforming models with manually tuned or fixed gating values.  

Figure 7 illustrates two learning curves, the first comparing the validation accuracy across epochs of the LBIN model with the $g$ values manually set to 0,0.5,1 or left fully learnable, while the second compares the validation accuracy across epochs of the BN, GN, IN, and LBIN models on CIFAR 10. From its left sub-figure, we can observe that training the LBIN with only local instance normalization ($g=1$ case) leads to the lowest test accuracy across epochs. On the other hand, the learning curve is more stable along with the highest performance under the learnable $g$ setting.

Meanwhile, the right subfigure (b) shows that the IN is the worst-performing scheme and has high variance in its test accuracy, demonstrating its lower stability and generalization. The GN and BN schemes, although better performing, have varying test accuracies, again showing their lower stability. On the other hand, the LBIN not only has consistently higher accuracy across epochs among all the normalization schemes but is also significantly stable, with its accuracy varying less compared to the other schemes, demonstrating improved generalization. 
\section{Discussion}
We now analyze the impact of different normalization methods on the robustness and invariance of the models. We first observed that our Local Block Instance Normalization (LBIN) method made the networks invariant and robust to several irrelevant style variations and image corruptions. This can be observed from Tables 2 and 3 for the CIFAR-10/100 datasets, where the robustness of a VGG-16 model trained with different normalization scheme were compared under 10 different image corruptions used in the CIFAR-10-C dataset. The results of the table clearly demonstrate that models trained using our Local Block Instance Normalization scheme were more robust, as was apparent from their lower corruption error (CE) across different perturbations and mean corruption error (mCE) compared to Batch-Normalized (BN), Instance-Normalized (IN), Group-Normalized (GN), and Batch-Instance Normalized  (BIN) variants. Notably, LBIN excels at mitigating non-uniform perturbations, including \emph{Defocus}, \emph{Glass blur}, and \emph{Fog}, along with simple \emph{brightness} and \emph{contrast} shifts on both the CIFAR datasets. 

While BN relies on global batch statistics that can be skewed by localized noise, LBIN’s sliding window approach ($M \times N$) restricts the influence of corruptions to their local spatial neighborhood. This localization prevents a few \emph{noisy} pixels in a region from affecting the statistics in another \emph{cleaner} region elsewhere. This makes the normalization process decoupled and more adaptive to regional changes, allowing it to preserve structural features even under complex image corruptions.

Furthermore, to test its efficacy in open, real-world scenarios, we tested how robust an object detector model would be when its features were normalized using our LBIN scheme. Towards this end, we trained a Faster-RCNN object detector on the Pascal VOC-2007 dataset with a VGG-16 backbone using five normalization methods, i.e, batch-normalization (BN), Batch-instance normalization (BIN), Group Normalization (GN), Instance Normalization (IN), and our Local Block Instance Normalization. From the results of our experiments, we found that the detectors trained with our LBIN exhibited lower mean corruption error (mCE) and lower performance degradation under different image perturbations than both the BN and BIN variants. For instance, under shot noise, the Faster-RCNN model with batch-normalized VGG-16 exhibited a high CE of \textbf{127.79}. On the other hand, the BIN and IN-normalized models were more robust with CEs of \textbf{97.83} and \textbf{97.01}, respectively. However, our LBIN model outperformed both, achieving a CE of \textbf{95.4}. Even under complex and non-uniform Defocus and Fog blur, our LBIN model was more robust with lower CEs on both these corruptions compared to both the BIN and BN variants. Although the IN scheme was more robust against several corruptions than our LBIN, it had a much lower mean average precision than LBIN, demonstrating its poorer generalization. Despite this fact, the LBIN outperformed the IN variant under \emph{shot noise} and \emph{fog blur}. 

These results underscore the importance of the local feature normalization method in learning representations that are not only robust against uniform image corruptions (brightness and contrast changes) but also the more challenging non-uniform image corruptions (such as shot and impulse noise), which are common in real-world scenarios. Because these corruptions affect image regions with varying intensity, LBIN's local statistics consider the influence of only the neighboring pixels, allowing the normalization statistics to adapt according to the location of each pixel in the image. Thus, LBIN can be used as an effective normalization method to make deep learning models more robust against diverse image perturbations, establishing it as a more reliable alternative to Batch Normalization for deploying object detection models in real-world scenarios.

Beyond random noise, LBIN demonstrates inherent defensive properties against gradient-based adversarial attacks on par with batch normalization as was observed in Tables 5 and 6. We attribute this to two primary factors. 

\textbf{Batch Independence}: Unlike BN, LBIN statistics are derived solely from the individual image, eliminating \emph{batch leakage} where an adversarial sample can influence the features of clean samples in the same batch.

\textbf{Dynamic Adaptation}: Under an adversarial attack, the local mean and variance shift in tandem with the perturbation. This local adaptation acts as a \emph{statistical shock absorber}, smoothing the loss landscape and making it harder for attackers to find a single global direction that collapses the model’s internal representations.

Thus, our LBIN method allows deep learning models to learn representations that are robust not only to simple uniform lighting and contrast variations but also to complex and non-uniform corruptions, including different types of noises and blurs as well as adversarial perturbations. 

Despite its enhanced robustness, one limitation of our LBIN is its larger memory footprint. The cost of normalizing a feature map of size $H\times W$ with our LBIN using square blocks of size $M\times M$ is $O(H\times W\times M^2 + N\times H\times W)$, where $H\times W\times M^2$ is the cost of local block normalization, while $N\times H\times W$ is the cost of batch normalization ($N$ being the batch size). Although this is higher than Batch-Instance Normalization ($O(H\times W + N\times H\times W)$) and Batch Normalization ($O(N\times H\times W)$), this higher complexity trade-off provides it with the ability to compute adaptive local image statistics at each location, leading to more dynamic and robust normalization.

\section{Conclusions and Future works}
In this work, we addressed the inherent sensitivity of Convolutional Neural Networks (CNNs) to noise and style variations by introducing Local Block Instance Normalization (LBIN). We demonstrated that the standard CNNs reliability on Batch Normalization makes them vulnerable to small image perturbations due to their reliance on mean and variance statistics calculated on a batch of images. Because these models depend on aggregated batch statistics, they can fail to generalize under small image perturbations or style variations, such as brightness shifts, that can deviate from training distribution.  
\newline Although Instance Normalization offers a partial solution by computing the per-image mean and variance statistics of each feature, making it more robust to image level shifts in uniform style variations, it suffered from two critical limitations. 

\textbf{1) Information loss}: It strips away all style information from the features, some of which can be useful for classification.

\textbf{2) Spatial rigidity:} Since it computes the global statistics from the image, it still struggles with non-uniform style changes that vary across the image and depend on local statistics.
\newline To overcome these challenges, Local Block Instance Normalization develops a spatially aware approach. This method synergistically combines the power of local instance normalization, where the means and variance are computed for each location locally, allowing the model to gain resilience against non-uniform image distortions, and Batch Normalization, which allows it to retain style features useful for classification. Crucially, we implemented a gating mechanism that allowed the model to dynamically balance global batch normalization and local instance normalization for each feature in every layer. This synergy allowed us to build robust models that remain invariant to non-uniform style variations while retaining semantic style cues that are crucial for model generalization. 

Experiments on several standard image classification and detection benchmarks, including the CIFAR datasets, Imagenet, and the Pascal VOC dataset, demonstrated that models equipped with Local Block Instance Normalization (LBIN) outperform competitive baselines in adversarial and noisy environments. Specifically, LBIN showed superior robustness under 10 different types of image corruptions including

1) Atmospheric/optical perturbations: $brightness$ and $contrast$ shifts. 

2) Noise types: including $shot \ noise$, $impulse \ noise$, and $gaussian \ noise$

3) Blur effects: $glass, \ defocus, $and $zoom \ blur$ compared to other competitive baselines. Furthermore, LBIN also demonstrated superior resilience to adversarial attacks compared to Batch-Normalization. The result of these experiments indicates that LBIN is a robust alternative to standard normalization techniques, providing deep convolutional networks with the stability required for deployment in unpredictable, real-world environments. 
\newline While LBIN has proven robust against synthetic corruptions, several avenues exist to extend its utility across different domains and architecture. Some of them include:

1) Cross-domain generalization: Exploring the performance and robustness of LBIN on domain adaptation tasks is a promising direction on future research. Although this work established the superiority of LBIN to simple image perturbations, LBIN can also show improved generalization across entirely different domains owing to its \emph{style} normalization capabilities. Furthermore, testing LBIN in robotics and autonomous driving scenarios where the models must generalize to \emph{noisy} and style-inconsistent real world would be ripe avenue for exploration.

2) Adaptive Block-size selection: Although in this work, we used a fixed block size in our normalization schemes across different expriments, we could also explore a different architecture where the block size can be \emph{adapted} according to the data. This can be achieved by using gaussian filters with a learnable size filter, that can effectively \emph{learn} the size and dimensions of the spatial window instead of using fixed sized rectangular windows. This would allow different layers or features to learn different spatial extents for computing the mean and variance statistics, making the process highly adaptive and dynamic based on the model and the dataset.

\section{Funding}
No funding was received from any organization for conducting the study and the experiments.

\section{Declaration of competing interests} 
The authors declare that they have no known competing financial interests or personal relationships that could have appeared to influence the work in this paper.

\section{Acknowledgments}
The author would like to thank DPD Group UK and the Google Colaboratory team for the resources used for training and testing the Deep Learning models. This project was an independent undertaking, and neither DPDGroup UK nor Google had any mutual or financial interest in this project.

\section{Data availability}
All the datasets that are analyzed and used in our experiments are freely available for public use and research in the following repositories: \href{https://www.cs.toronto.edu/~kriz/cifar.html}{CIFAR 10}, \href{https://www.robots.ox.ac.uk/~vgg/projects/pascal/VOC/voc2007/index.html}{Pascal VOC 2007}, \href{https://www.image-net.org/}{ImageNet}, and the CIFAR dataset is present as a Mendeley formats at https://data.mendeley.com/datasets/kfjcsbhhss/1, and can be cited as: Rai, Arpit (2024), “CIFAR10”, Mendeley Data, V2, doi: 10.17632/kfjcsbhhss.2, Rai, Arpit (2023). The Pascal VOC and Imagenet datasets can be cited as "Everingham, M., Van Gool, L., Williams, C.K.I. et al. The Pascal Visual Object Classes (VOC) Challenge. Int J Comput Vis 88, 303–338 (2010). https://doi.org/10.1007/s11263-009-0275-4"; and "Deng, J. et al. (2009), ImageNet: A Large-Scale Hierarchical Image Database”. The different transformations applied to the datasets during the experiments are part of the \href{https://www.tensorflow.org/}{Tensorflow} \citep{tensorflow2015-whitepaper}, the \href{https://www.tensorflow.org/api_docs/python/tf/keras/preprocessing/image}{tensorflow image processing}, and \href{https://www.tensorflow.org/addons/api_docs/python/tfa}{the tensorflow-addons library}.

\section{Declaration of generative AI and AI-assisted technologies in the manuscript preparation process}
During the preparation of the work, the author(s) used Gemini 3 Flash to refine and improve the readability of the original text written by the author. After using this tool/service, the author(s) manually reviewed and edited the content as needed and take full responsibility for the content of the article published.




\clearpage 




\section{}\label{}

\printcredits
\section{Appendices}
\subsection{A. Code for the Local Batch Instance Normalization layer in Tensorflow}
\begin{lstlisting}[language=Python,breaklines=true, breakatwhitespace=true]
from tensorflow.keras import layers, regularizers

from tensorflow.keras import backend as K

class LocalBlockInstanceNormalization(layers.Layer):
    def __init__(self, epsilon=1e-5, momentum=0.99, axis=3, scale=True,center=True,**kwargs):
        super(LocalBlockInstanceNormalization, self).__init__(**kwargs)
        self.block_size = 9
        self.epsilon = epsilon
        self.momentum = momentum
        self.scale = scale

    def build(self, input_shape):
        channels = input_shape[-1]

        # This assigns larger block size to earlier layers, since they need larger receptive fields for effective normalization and lower block size to deeper layers since they already have a large receptive field.
        if channels == 64:
            self.block_size=9
        if channels == 256:
            self.block_size=4
        if channels == 512:
            self.block_size=3
        if channels is None:
            raise ValueError('Channel dimension must be known for LocalBlockInstanceNormalization.')
            
        self.gamma = self.add_weight(
            name='gamma',
            shape=(channels,),
            initializer='ones',
            trainable=True
        )
        self.beta = self.add_weight(
            name='beta',
            shape=(channels,),
            initializer='zeros',
            trainable=True
        )

        #The gating parameter that modulates between local normalization and global normalization.
        self.gate = self.add_weight(
            name='gate',
            shape=(channels,),
            initializer='zeros',
            trainable=True,
            constraint=lambda x: tf.clip_by_value(x, 0.0, 1.0)
        )
        # Moving mean and variance for inference
        self.moving_mean = self.add_weight(
            name='moving_mean',
            shape=(channels,),
            initializer='zeros',
            trainable=False
        )
        self.moving_variance = self.add_weight(
            name='moving_variance',
            shape=(channels,),
            initializer='ones',
            trainable=False
        )
        super(LocalBlockInstanceNormalization, self).build(input_shape)
        
    def call(self, inputs, training=None):
        inputs = tf.cast(inputs, tf.float32)
        gamma_reshaped = tf.reshape(self.gamma, [1, 1, 1, -1])
        beta_reshaped = tf.reshape(self.beta, [1, 1, 1, -1])

        # Define standard batch normalization update during training. (Along with updating moving_mean and variances.)
        def training_normalization():
            batch_mean, batch_var = tf.nn.moments(inputs, axes=[0, 1, 2], 
            
            keepdims=True)
            # Update moving statistics
            self.moving_mean.assign(self.moving_mean * self.momentum + 
            tf.squeeze(batch_mean) * (1 - self.momentum))
            self.moving_variance.assign(self.moving_variance * self.momentum + 
            tf.squeeze(batch_var) * (1 - self.momentum))
            
            x_batch = (inputs - batch_mean) / tf.sqrt(batch_var + self.epsilon)
            return x_batch

        #Define the value inferred from the computed batch normalization statistics during inference
        def inference_normalization():
            x_batch = (inputs - self.moving_mean) / tf.sqrt(self.moving_variance + self.epsilon)
            return x_batch

        if training is None:
             training = K.learning_phase()
            
        x_batch = tf.cond(tf.cast(training, tf.bool), training_normalization, inference_normalization)
        
        # Calculate the local mean at each location using average pooling
        local_mean = tf.nn.avg_pool(
            inputs,
            ksize=[1, self.block_size, self.block_size, 1],
            strides=[1, 1, 1, 1],
            padding='SAME',
            data_format='NHWC'
        )

        # Calculate the mean absolute deviations (MAD) at each location which will be used in the denominator of the normalization scheme.
        abs_diff = tf.abs(inputs - local_mean)
        local_mad = tf.nn.avg_pool(
            abs_diff,
            ksize=[1, self.block_size, self.block_size, 1],
            strides=[1, 1, 1, 1],
            padding='SAME',
            data_format='NHWC'
        )
        # Use the calculated local mean and MAD statistics to compute Local Instance Normalization outputs
        normalized_output = (inputs - local_mean) / (local_mad + self.epsilon)

        # Use gate parameters to dynamically weigh batch normalization vs local instance normalization for each feature
        output = self.gate * normalized_output + (1 - self.gate) * x_batch
        
        if self.scale:
            output = output * gamma_reshaped + beta_reshaped
        else:
            output = output + beta_reshaped
        return output

\end{lstlisting}

\bibliographystyle{elsarticle-num}

\bibliography{cas-refs}


\section{Author Biography}
\begin{minipage}[t]{0.2\textwidth}
\vspace{0pt} %
\includegraphics[width= \textwidth,height=4cm]{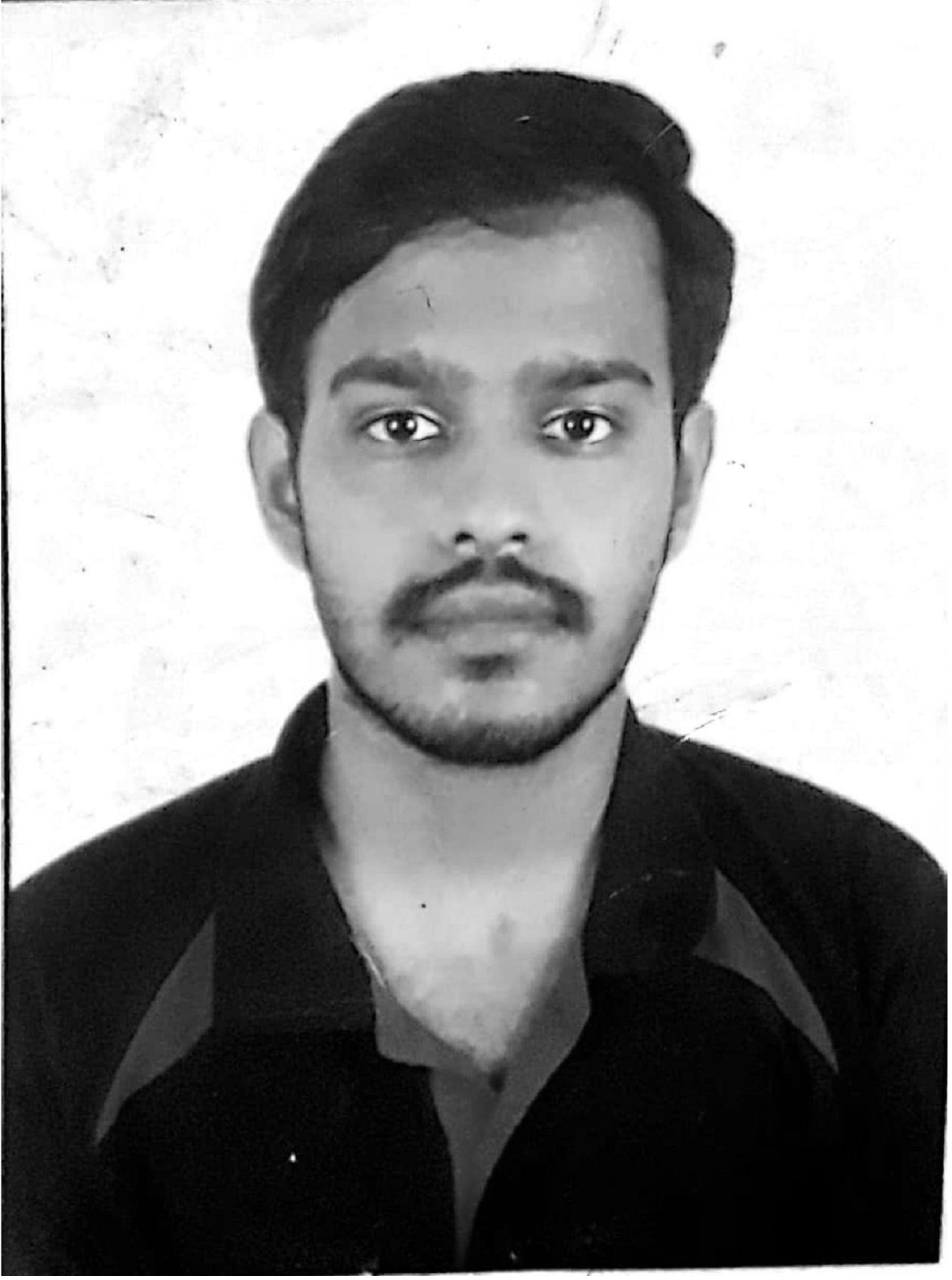}
\end{minipage}
\hfill
\begin{minipage}[t]{0.75\textwidth}
\vspace{0pt} %
\emph{Arpit Rai} has obtained his MSc from the University of Edinburgh in 2022 and a Bachelor’s in Computer Science and Engineering from IIT (ISM) Dhanbad in 2019. His research interests include generalization of deep neural networks, image processing, and application of computer vision for object detection, classification, and segmentation. During his free time, he likes to listen to music, watch anime, and read books.
\end{minipage}

\end{document}